\documentclass[sn-mathphys-num]{sn-jnl}

\usepackage{graphicx}
\usepackage{amsmath,amssymb,amsfonts}
\usepackage{amsthm}
\usepackage{mathrsfs}
\usepackage[title]{appendix}
\usepackage{xcolor}
\usepackage{textcomp}
\usepackage{booktabs}
\usepackage{tabularx}
\usepackage{algorithm}
\usepackage{algorithmic}

\usepackage[utf8]{inputenc} 
\usepackage[T1]{fontenc}    
\usepackage{url}            
\usepackage{amsfonts}       
\usepackage{nicefrac}       
\usepackage{microtype}      
\usepackage{lipsum}
\usepackage{fancyhdr}       
\usepackage{graphicx}       
\graphicspath{{media/}}     

\usepackage{subcaption}
\usepackage{caption}
\usepackage{xcolor}

\makeatletter
\newcommand*{\rom}[1]{\expandafter\@slowromancap\romannumeral #1@}
\makeatother
\renewcommand{\figurename}{Figure}

\begin{document}

\title[Generative Diagnostic Completion]{HELIOS: Generative Multi-modal Imputation Preserves Turbulent Instability Signatures in Fusion Plasmas}



\author*[1]{\fnm{Anirban} \sur{Samaddar}}\email{asamaddar@anl.gov}
\equalcont{These authors contributed equally to this work.}

\author*[2]{\fnm{Semin} \sur{Joung}}\email{semin.joung@wisc.edu}
\equalcont{These authors contributed equally to this work.}

\author[1]{\fnm{Sandeep} \sur{Madireddy}} 
\author[3]{\fnm{Zachary} \sur{Daniel}} 
\author[3]{\fnm{Christopher} \sur{Hansen}} 
\author[2]{\fnm{David R.} \sur{Smith}} 
\author[4]{\fnm{Qian} \sur{Gong}} 
\author*[5]{\fnm{Fatima} \sur{Ebrahimi}}\email{ebrahimi@pppl.gov}

\affil[1]{\orgname{Argonne National Laboratory}, 
\orgaddress{\city{Lemont}, \postcode{60439}, \state{IL}, \country{United States of America}}}
\affil[2]{\orgdiv{Department of Nuclear Engineering \& Engineering Physics}, \orgname{University of Wisconsin--Madison}, 
\orgaddress{\city{Madison}, \postcode{53706}, \state{WI}, \country{United States of America}}}
\affil[3]{\orgdiv{Department of Applied Physics and Applied Mathematics}, \orgname{Columbia University}, 
\orgaddress{\city{New York}, \postcode{10027}, \state{NY}, \country{United States of America}}}
\affil[4]{\orgname{Oak Ridge National Laboratory}, 
\orgaddress{\city{Oak Ridge}, \postcode{37831}, \state{TN}, \country{United States of America}}}
\affil[5]{\orgname{Princeton Plasma Physics Laboratory}, 
\orgaddress{\city{Princeton}, \postcode{08543}, \state{NJ}, \country{United States of America}}}

\abstract{
Future fusion systems depend on complementary diagnostics, yet missing measurements can disrupt plasma-state inference. Reconstructing absent waveforms does not establish whether the physical information needed to interpret plasma dynamics is preserved. Here we introduce HELIOS, a self-supervised flow-matching generative model that learns a joint representation of multi-modal DIII-D measurements. Instead of learning fixed diagnostic-to-diagnostic mappings, one model conditionally reconstructs any-to-any diagnostic families from the measurements that remain available. Comparisons with a masked autoencoder highlight how the generative formulation affects within- and cross-diagnostic recoverability. HELIOS also preserves global temperature profile structure and inter-channel turbulent fluctuation relationships that local interpolation can distort. Independently trained models maintain information relevant to edge-localized-mode onset, confinement-state recognition and spatially resolved turbulence inference when supplied with HELIOS-completed measurements. These findings confirm downstream physical-information preservation, rather than waveform similarity alone, as a criterion for generative diagnostic completion and provide a reusable interface between incomplete measurements and specialized plasma models.
}


\maketitle

\section{Introduction}

Reliable operation of future fusion systems will require an evolving description of the plasma state assembled from measurements that are individually incomplete. Tokamaks, and other magnetically-confined plasmas, therefore integrate diagnostic systems with different physical sensitivities, sampling geometries and characteristic timescales, from magnetic and line-integrated measurements to local electron-temperature profiles and megahertz density fluctuations \cite{hutchinson2002principles,Bishop10.1162,Strait:2006kh,mckee1999beam,tobias2010commissioning}. Their complementary coverage is essential for understanding coupled plasma processes, but it also creates a vulnerability: a missing channel or diagnostic family can interrupt the information required by an otherwise functional predictor or analysis model \cite{boivin2005diii,joung2020deep,Nouailletas:2012ho,Joung:2018ju}.

Most machine-learning applications in fusion have been developed for specific targets and fixed diagnostic inputs, including equilibrium reconstruction, confinement-regime recognition, profile estimation and instability forecasting \cite{rea2019disruption,churchill2020deep,joung2020deep,joung2023gs,matos2020classification,gill2024real_confinement,abbate2021data,seo2021feedforward,joung2024elmnet}. A conventional diagnostic-to-diagnostic \cite{jalalvand2025multimodal} mapping is similarly tied to a prescribed direction of inference. A collection of separately trained, target-specific diagnostic maps is conceptually distinct from modelling one reusable joint measurement distribution due to requiring training many models for many diagnostics in modern tokamaks \cite{jalalvand2025multimodal}, where recent foundation models are increasingly used as reusable scientific representations, e.g., in Earth-system modelling and atomistic simulation \cite{bodnar2025aurora,zhu2026earth,yuan2026atomistic}. Foundation-style models in fusion offer an alternative by learning representations from heterogeneous measurements \cite{yang2026fusionmae,boschi2026tokamind,ji2026gentoka}. Yet collecting multiple measurements within a single network does not, by itself, establish that its learned representation can support arbitrary missing-data patterns, or that its outputs remain physically informative. The choice of generative formulation is therefore part of the scientific problem, rather than merely an implementation detail.

The distinction between signal reconstruction and physical-information recovery is particularly consequential for fluctuating plasmas. Pointwise error can be small even when spatial relationships, phase differences, cross-spectral power or inter-channel coherence are incorrect. Interpolation may reproduce the amplitude of a missing signal while transferring fluctuations from an adjacent viewing volume and thereby imposing artificial coherence. An appropriate generative model should instead use the surviving multi-modal diagnostic context to recover measurements that remain consistent with the fluctuation and profile information inferred from the experiment. Edge-localized modes (ELMs), observed simultaneously by spatially and temporally heterogeneous systems, provide an experimentally grounded setting in which to test these requirements \cite{hill1997review, loarte2003characteristics, li2025elm, yang2024tokamak}.

A further requirement arises when generated measurements are used beyond the reconstruction task. A completed diagnostic becomes scientifically useful if an independently trained model can use it to recover an instability signature, identify evidence of the confinement state or infer a spatially extended turbulence description. Studies of physics-aware predictive modelling and simulator correction show the value of connecting learned representations to physical workflows \cite{wang2025tcv,wang2026simulators}. In contrast to forecasting a plasma trajectory, diagnostic imputation conditionally reconstructs measurements within observed event contexts. This model-to-model information transfer is a first step toward using a generative measurement model as the basis of a conditional plasma-physics simulator: measurements consistent with the observed experimental context can be supplied to separate physics-oriented algorithms and evaluated in spaces not directly observed by the generator. Such a framework can also motivate future exchange of inferred physical quantities between generative and specialized models.

Here we present Heterogeneous-Experiment Learned Inference for Omni-modal, multi-frequency flow matching Sequences (HELIOS), a self-supervised flow-matching model trained on synchronized measurements spanning 276 channels and 3651 ELM events in DIII-D \cite{holcomb2024diii}. 
By modeling a joint multi-diagnostic distribution, HELIOS supports any-to-any conditional generation rather than a collection of prescribed input--output mappings \cite{jalalvand2025multimodal}. We first use comparisons of within- and cross-diagnostic recoverability to establish the importance of the learned generative representation. We then show that completed electron-temperature measurements retain spatial profile structure and that reconstructed beam emission spectroscopy (BES) signals \cite{mckee1999beam} preserve physically meaningful cross-spectral relationships. Finally, we test the completed signals with independently trained ELM-onset and confinement-state classifiers and a neural-stitching model that maps experimental context to spatially resolved turbulence quantities. Together, these results connect flexible diagnostic completion with the more demanding objective of retaining physical information for subsequent scientific inference.

\section{Results}

\subsection{A shared generative representation enables any-to-any diagnostic completion}

\begin{figure}[t]
        \centering
        \hspace*{-1.35cm}
        \includegraphics[width=.99\linewidth]{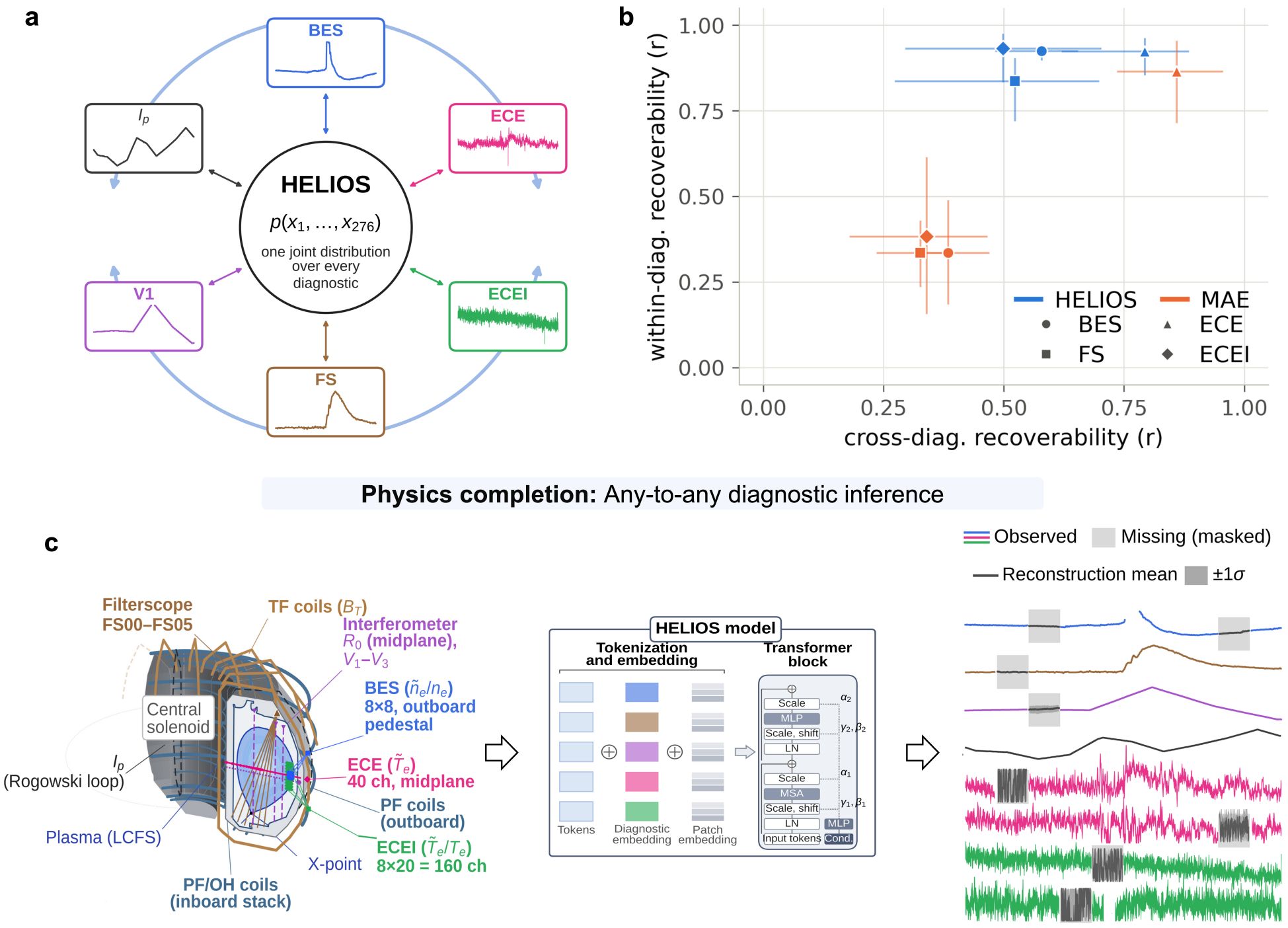}
        \caption{\textbf{HELIOS supports physics-oriented any-to-any diagnostic inference through a shared generative representation.} \textbf{a}, HELIOS diagram emphasizes learning any-to-any diagnostic inference from a learned joint distribution over the diagnostics. \textbf{b}, Within-diagnostic recoverability (vertical axis) versus cross-diagnostic recoverability (horizontal axis), both measured by Pearson correlation $r$ for withheld entries. Marker shapes denote BES (circles), FS (squares), ECE (triangles) and ECEI (diamonds); blue indicates HELIOS and orange indicates MAE. Error bars show the plotted variation. \textbf{c}, Schematic representation (left) of DIII-D device geometry and diagnostic positions; annotations identify BES, FS, ECE, ECEI, interferometry, plasma-current and magnetic-field measurements, HELIOS flow matching transformer model (center), and completed trajectories (right) show that masks (grey) can be flexibly chosen and HELIOS completes the missing (masked) segments with reconstruction mean (in black) and uncertainty (dark grey).
        }
        \hspace*{-23.35cm}
        \label{fig:global}
\end{figure}

We first ask whether a single generative model can recover different measurement families when the available experimental context changes, without training a separate model for each source--target combination. The ability to represent diverse observation constraints is particularly important in scientific generative models, where architecture and physical structure can affect fidelity \cite{wang2025units,wang2026fundiff}. HELIOS (described in Sec.~\ref{sec:method}) is trained using self-supervised flow matching on synchronized measurements from 3651 ELM events in DIII-D, with 276 channels spanning local density fluctuations, electron-temperature fluctuations and profiles, visible light emission, interferometry and global device state (Fig.~\ref{fig:global}c left). These diagnostics observe complementary aspects of the same evolving event, but differ substantially in their physical sensitivity and spatial resolution. Rather than mapping a fixed collection of inputs to a predetermined output, HELIOS (Fig.~\ref{fig:global}a) represents their joint measurement distribution, $p(x_1,\ldots,x_{n})$, where $n=276$, and uses the remaining observed channels as constraints when generating unavailable entries.

Fig.~\ref{fig:global}c illustrates how the same model is applied under changing patterns of measurement availability. Synchronized trajectories are tokenized and embedded by diagnostic identity and temporal patch before entering a transformer-based flow-matching network. During generation, the observed portions of the multi-modal diagnostic trajectory remain conditioned on the known measurements while the masked portions are evolved from noise with the learned velocity field (Sec.~\ref{sec:method}). The grey patches can therefore denote missing time intervals within an individual channel, missing channels within a diagnostic or the loss of an entire diagnostic family. The recovered traces occupy the previously unavailable regions, whereas the measured parts provide the conditioning context. The circular diagram (Fig.~\ref{fig:global}a) emphasizes a central architectural property: the roles of the diagnostic families as conditioning inputs or generation targets can change without learning a new unidirectional diagnostic-to-diagnostic mapping. This is the operational meaning of any-to-any inference in the present study.

The capability to accept arbitrary masks does not, by itself, show that a learned representation contains sufficient information to reconstruct the underlying diagnostic relationships. We consequently compare two distinct reconstruction regimes in Fig.~\ref{fig:global}b. The horizontal coordinate, cross-diagnostic recoverability, measures the Pearson correlation $r$ when all channels of a diagnostic family are withheld and the model must infer them from other families. The vertical coordinate, within-diagnostic recoverability, measures $r$ when 50\% of channels in the target diagnostic are masked while its remaining channels and other diagnostic measurements remain available. The four marker shapes identify BES, which measures localized plasma fluctuations from neutral-beam light emission \cite{mckee1999beam}, filterscope (FS) measurements of line-integrated deuterium Balmer-$\alpha$ ($D_\alpha$) emission associated with edge-plasma and divertor activity \cite{colchin2003filterscope,herfindal2024calibration}, electron cyclotron emission (ECE) radiometry, which resolves the radial evolution of electron temperature \cite{truong2014high}, and electron cyclotron emission imaging (ECEI), which captures two-dimensional electron-temperature fluctuations \cite{tobias2010commissioning}, and blue and orange identify HELIOS and the masked-autoencoder (MAE, described in Sec.~\ref{sec:MAE}) comparison, respectively. 

The difference between horizontal and vertical coordinates provides direct information about where reconstruction constraints originate. A family may be recoverable when some of its own spatial or temporal measurements survive, but considerably less constrained when only other diagnostics remain. Conversely, appreciable cross-diagnostic recoverability implies shared information distributed across otherwise distinct measurements. The displacement between the blue and orange markers shows that the learned model architecture and training formulation affect how successfully these constraints are represented. HELIOS exhibits stronger within-diagnostic recovery and better cross-diagnostic recovery for several of the displayed families. The relevant architectural criterion is therefore not merely whether a network can generate plausible waveforms; it is whether the representation can use both within-family and between-family measurement structure under different conditioning regimes.

The broader masking analysis in Extended Data Fig.~\ref{fig:masking} makes this dependence quantitative. As the randomly hidden fraction increases from 10 to 80\%, recovery progressively degrades, although HELIOS maintains a median masked-entry correlation of at least 0.96 at 50\% masking and approximately 0.94 at 80\%. Whole-family removal is less forgiving: FS and ECE contain information that is partly recoverable from the other diagnostics, while the localized, high-dimensional BES and ECEI fluctuations are less constrained by the surviving measurements. Thus, any-to-any generation describes the flexibility of the model's conditional interface, not equivalent reconstruction accuracy for every diagnostic. The next tests assess whether this architecture preserves the physical content carried by reconstructed measurements, rather than only their pointwise correlation with the originals.

\subsection{Recovering spatiotemporal electron-temperature structure}

\begin{figure}[htbp]
        \centering
        \hspace*{-1.35cm}
        \includegraphics[width=.95\linewidth]{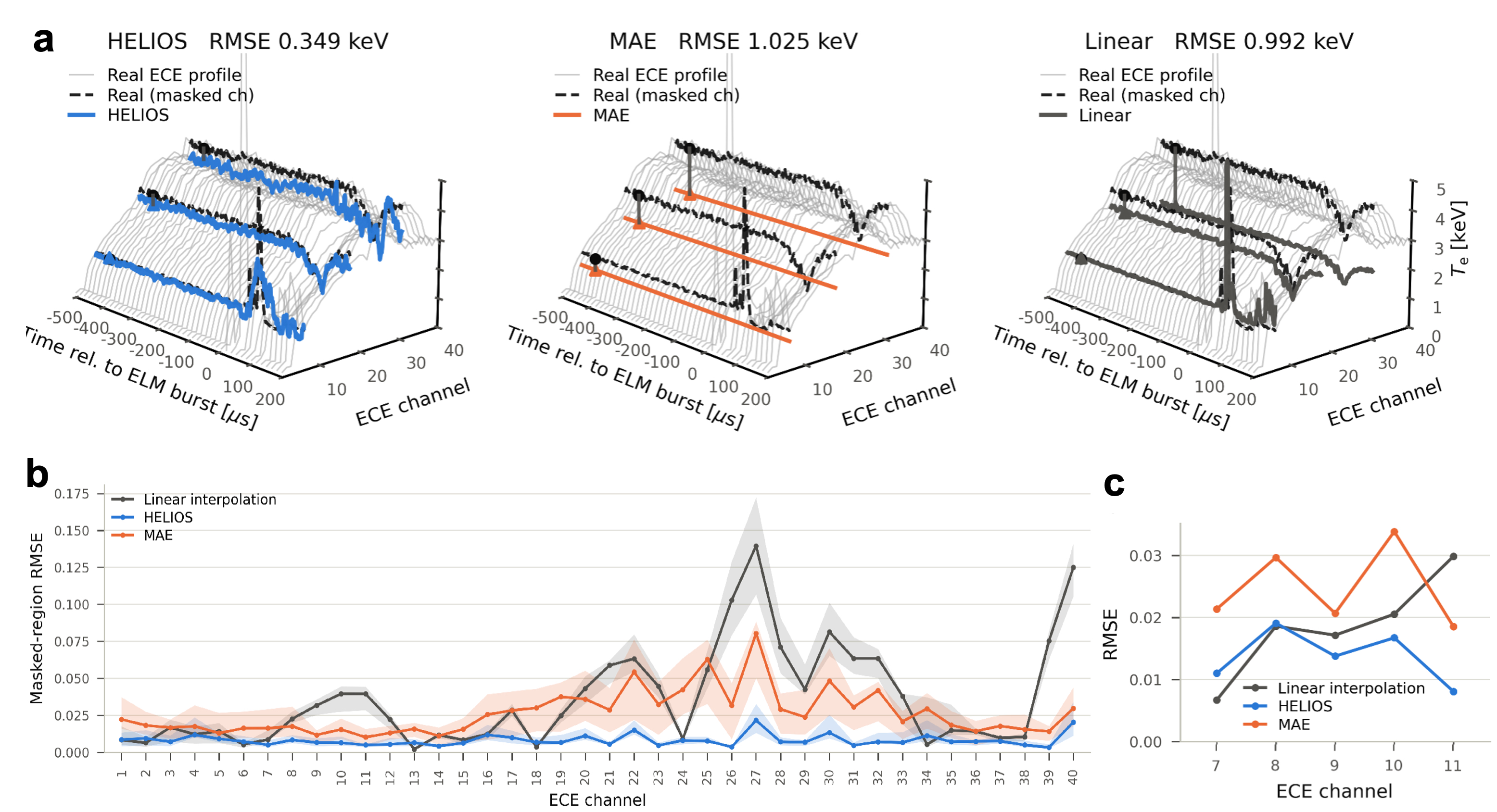}
        \caption{\textbf{Conditional generation recovers the spatiotemporal structure of electron-temperature profiles.} \textbf{a}, Three-dimensional ECE profiles plotted against ECE channel, time relative to ELM onset ($t=0$) and electron temperature $T_e$ (keV). Thin grey lines show measured profiles, black dashed lines show measured values at the withheld channels, and colored traces show reconstructed channels: HELIOS (blue), MAE (orange) and linear interpolation (dark grey). RMSE values for the displayed examples appear above each panel. \textbf{b}, Masked-channel RMSE versus ECE channel (1--40) for the three methods; shaded regions show the plotted variability. \textbf{c}, Masked-region RMSE versus ECE channel for the contiguous five-channel test (channels 7--11).%
        }
        \hspace*{-23.35cm}
        \label{fig:ece}
\end{figure}

We next examine the reconstruction of an observable whose physical significance is expressed in an evolving spatial profile. The 40-channel ECE diagnostic measures electron-temperature trajectories at ordered viewing locations, which span the plasma cross-section; a missing channel removes part of the local temperature information, including its variation around the ELM burst. In Fig.~\ref{fig:ece}a we compare HELIOS with MAE and instantaneous linear interpolation along the ECE channel coordinate. Each trial hides one entire channel trajectory while preserving the other ECE channels and the available measurements from the remaining diagnostics. Three channel positions are selected for visualization, spanning different regions of the profile, and the independently generated traces are displayed together with the measured profiles in a single three-dimensional representation. Importantly, the three highlighted channels were reconstructed in separate one-channel-missing experiments, not simultaneously removed in a single run (see Methods).

The three axes in Fig.~\ref{fig:ece}a follow ordered ECE channel, time relative to the ELM burst and electron temperature $T_e$ in keV; $t=0$ denotes the ELM event. The thin grey curves represent the measured temperature profile, with the black dashed traces identifying the true values of the channels that are withheld in the corresponding trials. Against these measured trajectories, the blue HELIOS curves follow the transient profile evolution more closely than the orange MAE or dark-grey interpolated curves in the displayed example. The RMSE values reported for these representative reconstructions are 0.349~keV (HELIOS), 1.025~keV (MAE) and 0.992~keV (linear interpolation). These comparisons reveal that restoring a missing channel involves recovering its time-dependent response within the full profile, not simply filling a static spatial gap \cite{jalalvand2025multimodal}.

To assess whether this agreement extends beyond a selected event, each of the 40 ECE channels is in turn masked and reconstructed across the test data. Fig.~\ref{fig:ece}b reports channel-resolved RMSE on the missing samples, with the shaded regions depicting the spread represented in the plotted estimates. HELIOS has lower reconstruction error across almost the entire channel range. Its advantage is particularly apparent where the ECE temperature evolution cannot be adequately inferred from the two neighboring channel values at each instant. Some channel locations remain difficult, consistent with differences in measurement geometry and in the information shared with the rest of the diagnostic set.

A more demanding evaluation simultaneously removes five consecutive ECE channels, 7--11, rather than a single trajectory (Fig.~\ref{fig:ece}c). In this configuration, the interior of the missing region is separated from direct ECE observations by multiple channel spacings. Local interpolation is then driven by the profiles on either side of the gap, whereas HELIOS can draw on the surviving ECE profile, its temporal behavior and the remaining diagnostic families. The reported channelwise RMSE across the full evaluation set is generally smaller for HELIOS than for MAE and linear interpolation. This contrast supports the interpretation that the generative model learns a spatially and temporally distributed measurement structure that is not reducible to local interpolation.

The two masking configurations test complementary requirements: isolated-channel recovery shows how well individual temperature trajectories can be inferred, and contiguous masking tests whether larger profile structures remain recoverable when local neighboring observations are absent. Together, they establish the preservation of experimentally measured ECE profile information in both time and channel space. We would like to note that channel-index recovery is not identical to reconstructing an explicitly flux-coordinate-aligned temperature field since the physical sampling radius of a fixed ECE channel can change with discharge conditions. Nevertheless, it supplies an essential test of physically meaningful profile completion based on inter-channel relationships carrying the central physics information.

\subsection{Preserving cross-spectral relationships in reconstructed turbulence measurements}

\begin{figure}[htbp]
        \centering
        \hspace*{-1.35cm}
        \includegraphics[width=.95\linewidth]{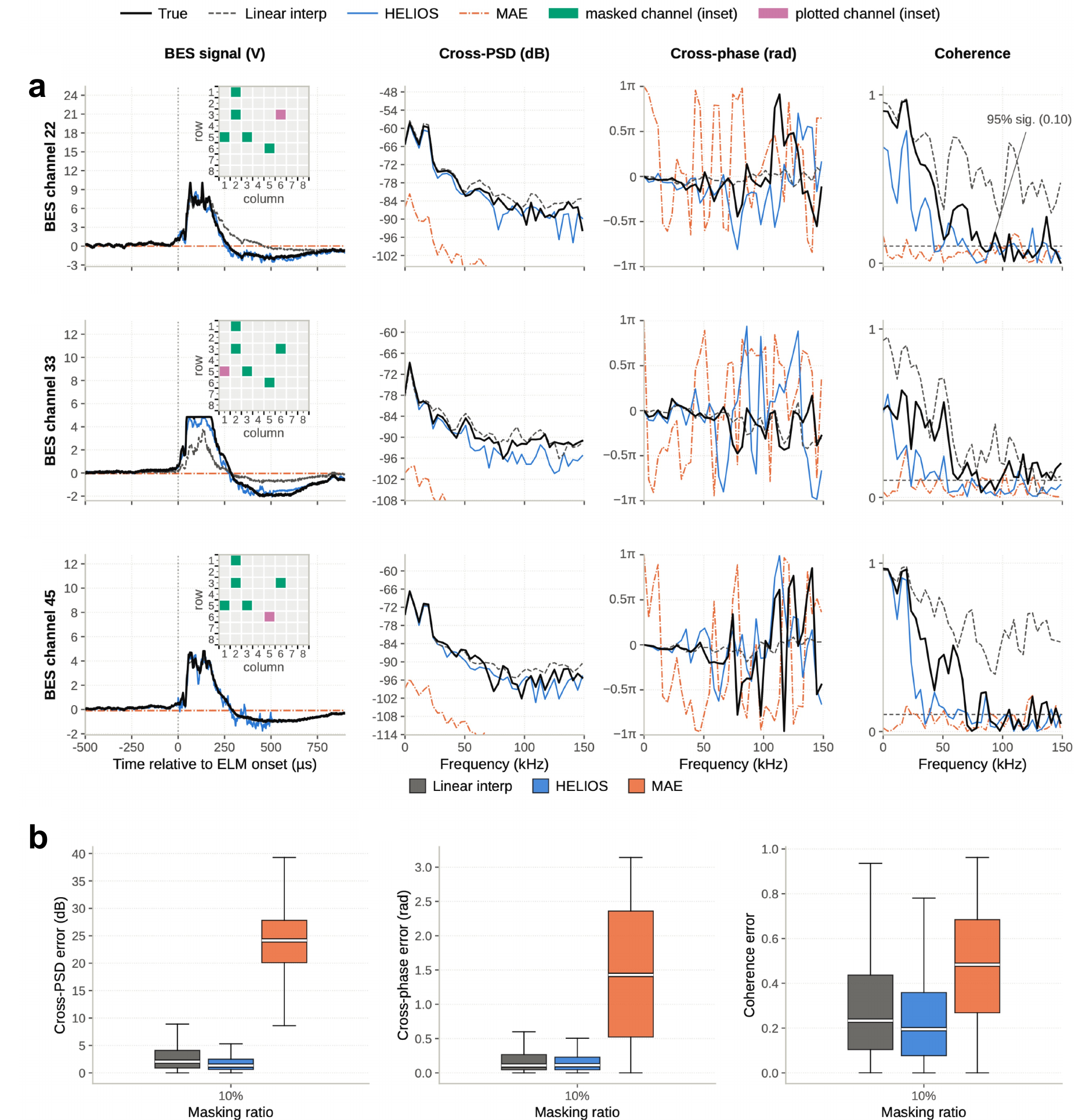}
        \caption{\textbf{HELIOS preserves inter-channel fluctuation relationships that local interpolation can distort.} \textbf{a}, Three representative BES-channel reconstructions: signal voltage versus time relative to ELM onset (first column); cross-power spectral density in dB, cross phase in rad and magnitude-squared coherence versus frequency in kHz (subsequent columns). 
        Array insets identify masked channels (green squares) and the plotted comparison channel (pink square); the horizontal dotted coherence guide denotes the plotted 95\% significance level. \textbf{b}, Distributions of absolute cross-power error (dB), circular cross-phase error (rad) and absolute coherence error for the 10\% BES masking experiment, evaluated in the 0--50~kHz pre-ELM band. Box colors identify linear interpolation (grey), HELIOS (blue), and MAE (orange).%
        }
        \hspace*{-23.35cm}
        \label{fig:bes}
\end{figure}

A different physical requirement emerges for beam emission spectroscopy (BES), where the correlations between spatially separated signals carry information about turbulent fluctuation structure. The DIII-D BES array contains $8\times8$ channels sampled at 1~MHz near the outboard edge. We randomly mask 10\% of its channels and reconstruct the missing trajectories with HELIOS, MAE or local interpolation along the poloidal direction in the same radial column. The purpose of this comparison is not limited to recovering the amplitude of an individual signal: a valid replacement should retain its relation to nearby measured signals, including their relative phase, cross-power and coherence. These quantities are computed from the cross-spectral density in the pre-ELM interval (see `BES cross-spectral reconstruction' in Methods).

Fig.~\ref{fig:bes}a presents three masked BES channels to illustrate the distinction. For each example, the first column is the signal amplitude versus time relative to ELM onset, while the next columns show the cross-power spectral density (in dB), cross phase (in rad) and magnitude-squared coherence as functions of frequency. Insets locate the masked and comparison channels within the array. Black curves are the measured reference; blue curves show HELIOS; dashed grey curves show local interpolation; and orange dash-dotted curves show MAE. The cross-spectral quantities compare the reconstructed channel with a neighboring (poloidal) observed channel, rather than measuring each channel independently. This choice directly tests whether the completion preserves fluctuation relationships across space.

In the illustrated time-domain traces, local interpolation sometimes reproduces the burst envelope because it is calculated from nearby channels. However, when the two spatial positions sample different fluctuations, the interpolation may also transfer details of the neighboring waveform and its noise into the missing location (middle row of Fig.~\ref{fig:bes}a). In the frequency domain this can be recognized as excessive reconstructed coherence: for several examples the grey coherence remains high at frequencies where the black measured reference has already decreased. Such agreement between the interpolated and neighboring signals is not independent evidence of a coherent plasma structure; it can arise from the interpolation procedure. MAE, by contrast, produces traces that fail to retain much of the observed burst and cross-spectral structure in the illustrated cases, including the cross-power levels. HELIOS more closely tracks the measured fluctuation envelope and its cross-spectral relationships without mechanically reproducing the same inter-channel coherence as the interpolation baseline.

We then evaluate the results statistically over the tested masked-channel reconstructions (Fig.~\ref{fig:bes}b). Absolute cross-power error, circular cross-phase error and absolute coherence error are calculated relative to the corresponding measured BES channel pair and summarized in the 0--50~kHz pre-ELM band. The first two error distributions show broadly comparable performance for HELIOS and local interpolation, both outperforming MAE in these comparisons. The distinction is clearest in the coherence error: the HELIOS distribution lies lower than the interpolation distribution, while MAE exhibits a substantially broader and higher error distribution. This is a more specific physical result than general waveform similarity, because coherence measures how much of a fluctuation is linearly related across the chosen spatial separation.

These observations establish a concrete meaning for physical-information preservation. A reconstruction may follow the amplitude envelope of a missing measurement yet introduce spatial correlations that were not present in the original fluctuation field. Conversely, a generative reconstruction that captures relationships among heterogeneous observations can retain physical attributes that matter for interpreting turbulence. The cross-spectral test therefore complements the profile experiment: Fig.~\ref{fig:ece} addresses spatially ordered electron-temperature evolution, whereas Fig.~\ref{fig:bes} tests whether a reconstructed high-bandwidth measurement remains consistent with inter-channel turbulent relationships.

\begin{figure}[t!]
        \centering
        \hspace*{-1.35cm}
        \includegraphics[width=.99\linewidth]{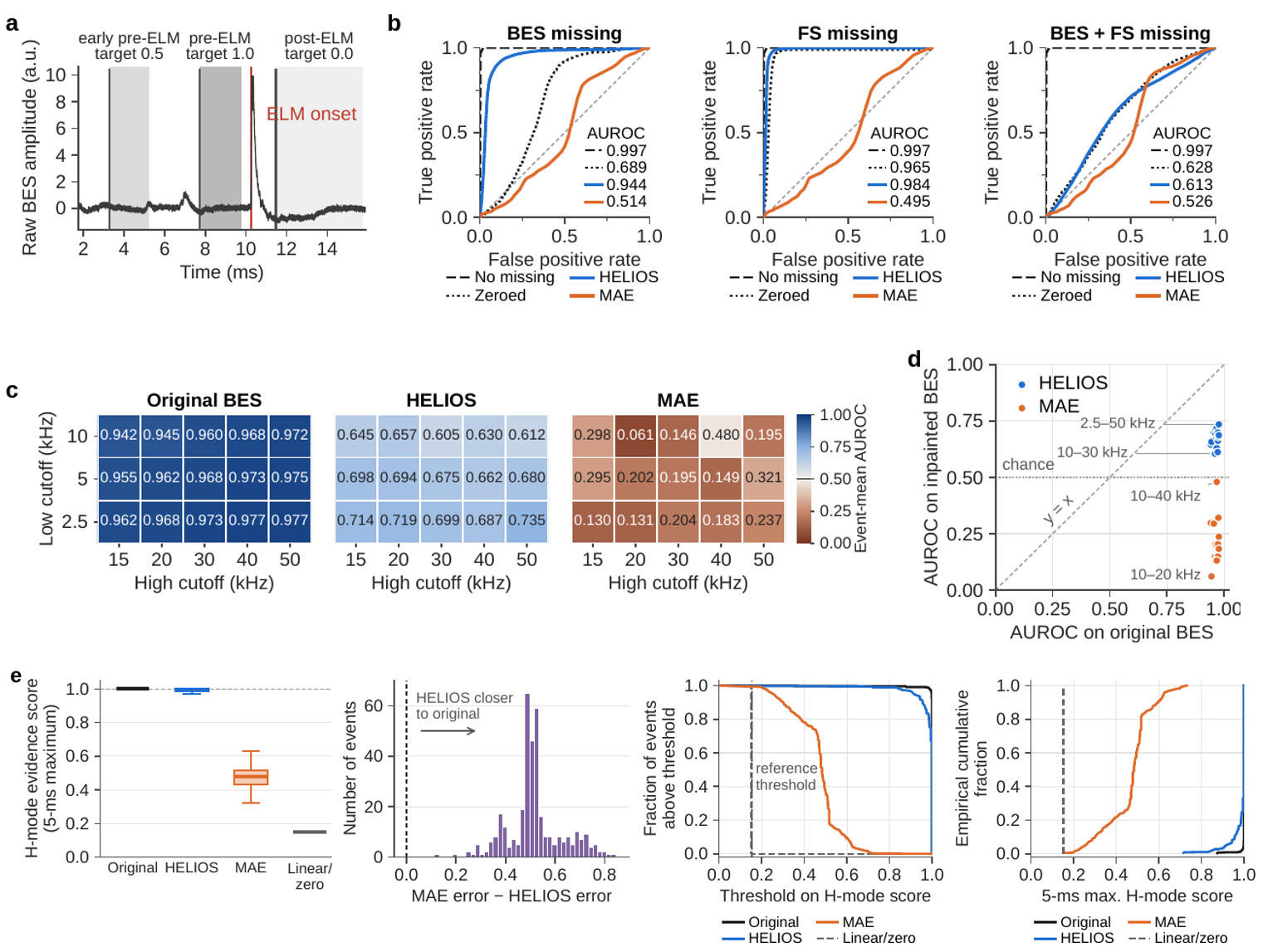}
        \caption{\textbf{Completed diagnostics preserves information needed for independently trained ELM and confinement-state inference.} \textbf{a}, Example BES voltage trace versus time (ms), with shaded classifier input intervals corresponding to early pre-ELM (target 0.5), pre-ELM (target 1.0) and post-ELM (target 0.0); the red line marks ELM onset. \textbf{b}, ELM-onset ROC curves (true positive rate versus false positive rate) for BES missing, FS missing and BES+FS missing. Black dashed: complete input; black dotted: zero-filled missing inputs; blue: HELIOS; orange: MAE. Legends give AUROC. \textbf{c}, BES-only ELM-onset AUROC heatmaps versus band-pass low cutoff (2.5, 5 and 10~kHz) and high cutoff (15, 20, 30, 40 and 50~kHz), for original, HELIOS and MAE BES. \textbf{d}, AUROC with completed BES (vertical axis) versus original BES (horizontal axis); grey guides mark identity and AUROC$=0.5$. \textbf{e}, H-mode evidence from the independent confinement classifier: eventwise 5-ms maximum score (first panel), MAE error minus HELIOS error (second), fraction of events exceeding each threshold (third), and empirical cumulative fraction versus maximum evidence score (fourth). Original inputs are black, HELIOS blue and MAE orange; grey denotes the linear/zero baseline where shown.%
        }
        \label{fig:downstream_elm}
\end{figure}

\subsection{Restored diagnostics retain ELM-onset and confinement-state information}

The preceding analyses examine properties of the reconstructed measurements directly. A complementary and more functional test is whether independently trained inference models can continue to use those measurements when the original diagnostic input is unavailable. We first train a neural ELM-onset predictor \cite{joung2024elmnet,joung2026explainable} using the labeled event database, independently of the HELIOS flow-matching objective. Fig.~\ref{fig:downstream_elm}a illustrates the training targets on a representative BES channel around the ELM onset: the early pre-ELM region is assigned a target of 0.5, the immediately pre-ELM region a target of 1.0, and the post-ELM region a target of 0.0. The shaded intervals indicate example input windows and the red vertical marker identifies the ELM burst onset. The predictor is subsequently evaluated with original inputs, missing channels replaced by zeros, or channels generated by HELIOS or MAE; the predictor weights are held fixed in the reconstruction comparisons.

Fig.~\ref{fig:downstream_elm}b isolates the role of the major diagnostic families by completely withholding BES, FS or both and evaluating the ELM-onset receiver-operating-characteristic (ROC) curve. When no inputs are missing, the predictor reaches area under the receiver operating characteristic (AUROC) 0.997. If the missing BES inputs are filled with zeros, AUROC falls to 0.689; the same replacement for FS alone retains AUROC 0.965. This asymmetry indicates that, for this trained predictor and event sample, the BES information makes a substantially greater contribution to onset discrimination than FS. With BES withheld, HELIOS completion restores AUROC to 0.944, whereas MAE yields 0.514. With FS withheld, the corresponding values are 0.984 for HELIOS and 0.495 for MAE. These results demonstrate that completion quality is not only a question of reconstructing an individual measurement: the recovered signals must retain precisely those event-dependent patterns that an independent classifier learned to use.

When both BES and FS are removed, the remaining diagnostic information is insufficient to recover the same level of ELM-onset discrimination. The AUROCs become 0.613 for HELIOS, 0.628 for zero filling and 0.526 for MAE, far below the complete-input value. Unlike the BES-only missing condition, this case provides limited contextual information for reconstructing the onset-specific fluctuations. The stronger HELIOS recovery in the BES-withheld case must therefore be understood together with the dependence on which observations survive. It is not a claim of uniformly accurate generation after removal of all onset-sensitive diagnostic information.

We next isolate the information carried by BES frequency content rather than combining all available diagnostics. For Fig.~\ref{fig:downstream_elm}c,d, independent BES-only onset inference is evaluated using 15 band-pass combinations defined by low-frequency cutoffs of 2.5, 5 and 10~kHz and high-frequency cutoffs of 15, 20, 30, 40 and 50~kHz. Each cell of the three heatmaps gives AUROC for one frequency band using original BES, HELIOS-generated BES or MAE-generated BES. The original BES yields approximately 0.94--0.98 across the tested bands, whereas HELIOS retains AUROC values of approximately 0.61--0.74.
MAE gives considerably lower AUROC in most combinations. Fig.~\ref{fig:downstream_elm}d places the original-input AUROC on the horizontal axis and the completed-input AUROC on the vertical axis, with the identity and AUROC$=0.5$ references. The systematic separation of the HELIOS and MAE points shows that HELIOS retains frequency-dependent information relevant to impending ELMs, even though full original-input discrimination is not fully recovered.

A second independent inference model tests whether restored BES retains evidence about the plasma operating regime. We use the established four-class BES classifier for L-mode, H-mode, QH-mode and wide-pedestal QH-mode, and evaluate it on the H-mode windows available in this study. Fig.~\ref{fig:downstream_elm}e summarizes the maximum H-mode evidence score measured over 5~ms. From left to right, the panels compare eventwise score distributions, the difference in absolute score error between MAE and HELIOS, the fraction of events above a varied H-mode evidence threshold, and the empirical cumulative distribution of the maximum score. HELIOS-completed BES gives scores concentrated close to the original-input response and preserves high evidence across a broad threshold range; the MAE and zero/linear alternatives substantially attenuate that response. The predominance of positive MAE-error minus HELIOS-error values further shows that HELIOS usually alters the original score less than MAE. In combination, the onset and regime experiments demonstrate that independently trained models can extract task-relevant information from generated diagnostics, extending the notion of completion beyond waveform reconstruction. This H-mode evaluation probes preservation of H-mode evidence within an H-mode sample, rather than classification performance over a fully balanced set of confinement regimes.

\begin{figure}[H]
        \centering
        \includegraphics[width=.98\linewidth]{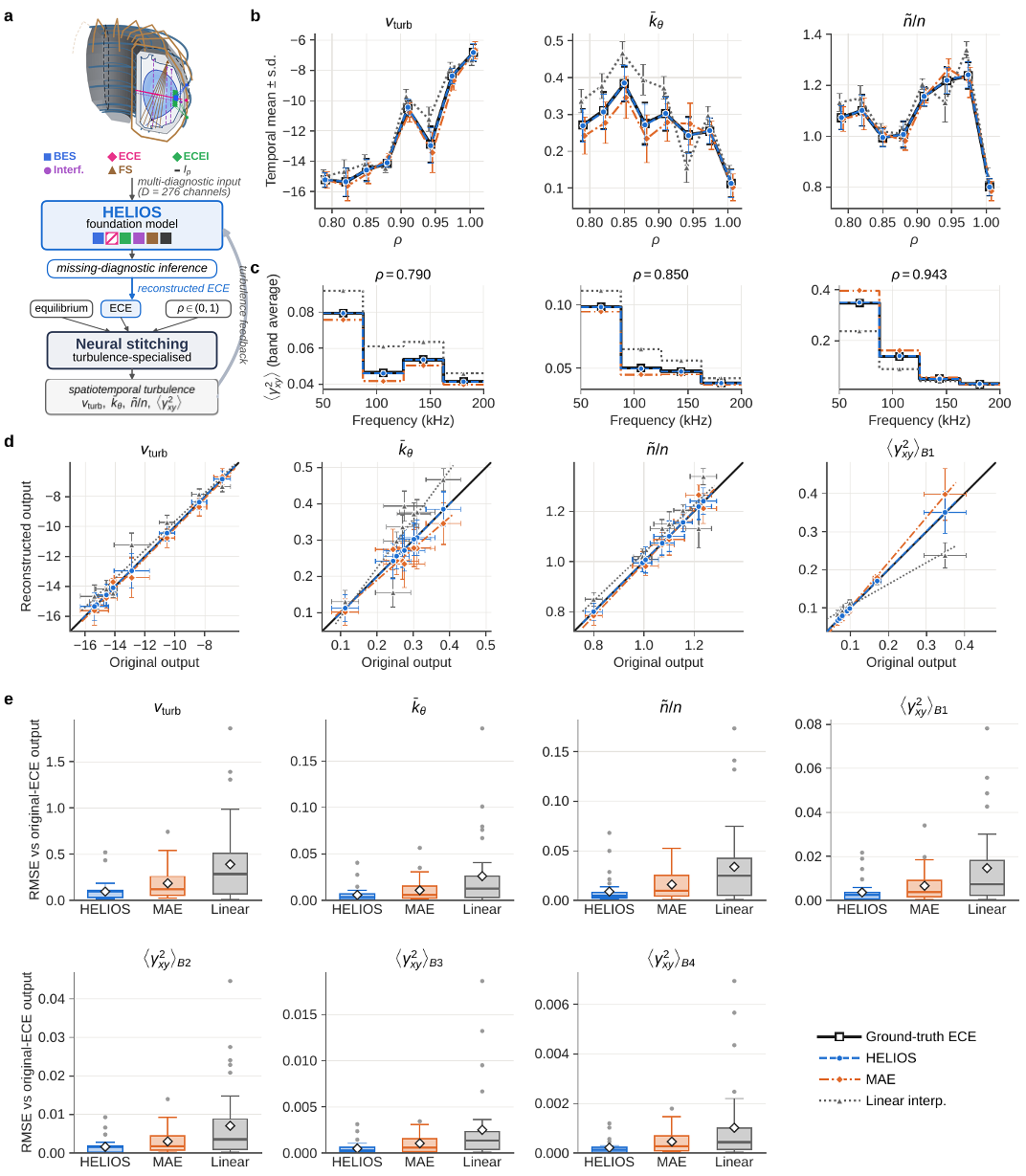}
        \caption{\textbf{Generative completion supplies physically consistent inputs for spatially resolved turbulence inference.} \textbf{a}, Schematic of diagnostic inputs, HELIOS ECE generation and the neural-stitching model, with outputs $v_{\mathrm{turb}}$, $\bar{k}_\theta$, $\widetilde n/n$ and band-averaged coherence at requested radius $\rho$. \textbf{b}, Radial profiles of the temporal mean and standard deviation of $v_{\mathrm{turb}}$, $\bar{k}_\theta$ and $\widetilde n/n$ versus $\rho$ for one ELM event. \textbf{c}, Band-averaged coherence versus frequency (50--200~kHz) for the same event at $\rho=0.790$, 0.850 and 0.943; horizontal steps represent frequency-bin averages. \textbf{d}, Parity plots of outputs from completed ECE (vertical axis) versus original ECE (horizontal axis) for the three turbulence quantities and first coherence band; black lines indicate identity. \textbf{e}, RMSE relative to the original-ECE stitching response for all seven inferred outputs over evaluated shots and times. In \textbf{b--e}, black represents original ECE, blue HELIOS, orange MAE and grey linear-interpolated ECE.%
        }
        \label{fig:downstream_stitching}
\end{figure}

\subsection{From conditional diagnostic generation to spatially resolved turbulence inference}

The final experiment evaluates whether generated measurements can serve as a modular input to a separate model that computes physical quantities outside the HELIOS diagnostic output space. This question motivates the use of a generative measurement model as a component of a physics-simulation workflow. In the system sketched in Fig.~\ref{fig:downstream_stitching}a, HELIOS infers an unavailable 40-channel ECE trajectory from the other synchronized observations of the same experimental event. The generated ECE is then supplied to a previously developed neural-stitching model \cite{joungSubmittedRadialResolutionEnhancement}, together with its unchanged equilibrium, magnetic and actuator inputs and a requested normalized flux coordinate $\rho$. The stitching model estimates the turbulence velocity $v_{\mathrm{turb}}$, mean poloidal wavenumber $\bar{k}_\theta$, relative density-fluctuation amplitude $\widetilde n/n$, and four band-averaged coherence outputs, at radial locations specified by $\rho$. Neither the turbulence outputs nor the stitching loss function were used to train HELIOS, and no joint retraining of the two networks is carried out.

The modular construction is important for interpreting what is generated. HELIOS does not directly output a turbulence field throughout the plasma. Instead, it generates measurements conditional on the experimentally observed context, and a separate physics-conditioned model converts those measurements into spatially distributed turbulence descriptors. The arrows in Fig.~\ref{fig:downstream_stitching}a distinguish the experimentally evaluated forward route, HELIOS $\rightarrow$ neural stitching, from the return arrow, which illustrates the possibility of using inferred turbulence structure as conditioning information for a future generative system. The experimental evidence in Fig.~\ref{fig:downstream_stitching}b--e is obtained exclusively from the fixed, forward composition. The return direction is the conceptual basis for possible future exchange of diagnostic and spatial physical information, rather than an iterative reconstruction demonstrated by these results.

For a representative ELM event, we apply the same frozen neural-stitching network to four ECE input conditions: the measured ECE, ECE completed by HELIOS, ECE completed by MAE and ECE supplied by linear interpolation. All other inputs and the evaluated radial coordinates are identical. Fig.~\ref{fig:downstream_stitching}b presents the temporal mean and standard deviation of $v_{\mathrm{turb}}$, $\bar{k}_\theta$ and $\widetilde n/n$ against $\rho$ for that event. Black curves denote the stitching output with the original measured ECE and are the computational reference throughout this experiment; blue, orange and grey show the HELIOS, MAE and linearly interpolated ECE conditions, respectively. The blue trajectories reproduce the principal changes across radius and generally remain nearer the black reference than the alternative reconstructions. The shaded or error-bar information expresses the temporal variability within the event, so the comparison concerns the reconstructed variation as well as the mean turbulence response.

The same event is also evaluated in frequency space. Fig.~\ref{fig:downstream_stitching}c shows the four coherence-band outputs across 50--200~kHz at three representative radial coordinates, $\rho=0.790$, 0.850 and 0.943. Each horizontal segment corresponds to a band-averaged model output, rather than a continuously sampled coherence spectrum. The corresponding black and blue step profiles remain close over the displayed bands and radii; the MAE and interpolated ECE inputs introduce larger deviations in several frequency intervals. This view is complementary to the radial traces because it tests whether the reconstructed measurement supports the spectral organization inferred by the independent turbulence model, not merely the magnitude of one radially varying quantity.

To quantify preservation at the level of individual model outputs, Fig.~\ref{fig:downstream_stitching}d compares the value obtained from a completed ECE profile (vertical axis) against that obtained from original ECE (horizontal axis). The comparison includes the three principal turbulence variables and the first coherence band, with the diagonal indicating exact agreement. HELIOS-derived values remain closer to this line in the displayed scatter and fitted trends than the outputs generated using the other missing-data treatments. We further aggregate over the evaluated shots and times in Fig.~\ref{fig:downstream_stitching}e, which reports the RMSE relative to the original-ECE stitching response for all seven quantities, including four separate coherence bands. HELIOS gives smaller and more concentrated errors across these outputs than the MAE and linear-interpolation inputs in the reported distributions. Notably, MAE achieves a higher correlation than HELIOS when the entire ECE diagnostic family is withheld (Extended Data Fig.~\ref{fig:masking}b), whereas HELIOS-completed ECE yields smaller errors in the turbulence quantities inferred by the independent neural-stitching model (Fig. ~\ref{fig:downstream_stitching}e). This contrast demonstrates that higher signal-level reconstruction correlation does not necessarily translate into better preservation of physically relevant information for downstream inference.

The principal finding is not that HELIOS directly simulates every turbulence quantity, but that context-conditioned generation produces measurement inputs that can be translated into physically meaningful, spatially extended predictions by an independently trained computational model. The robustness of the radial trends, frequency-dependent coherence outputs and multi-event RMSE indicates that the preserved information is useful outside the signal space and training objective of the generator. This establishes an experimentally evaluated interface between generative diagnostic inference and spatially resolved turbulence computation, and provides a concrete basis for future modular plasma models in which measurements and inferred physical fields constrain one another.

\section{Discussion}

The central contribution of HELIOS is a demonstration that generative reconstruction \cite{yang2026fusionmae,boschi2026tokamind,ji2026gentoka} can preserve the physical information required to interpret and use experimental measurements. The comparison between within- and cross-diagnostic recoverability reveals why model choice matters in a multi-measurement foundation-model setting. The same diagnostic may be recoverable from its remaining channels but substantially less recoverable when its entire family is withheld, and different architectures encode those dependencies with different fidelity. Modeling a shared distribution through flow matching supplies a flexible route to conditional inference across source--target diagnostic configurations, rather than committing to one fixed diagnostic mapping.

The complementary tests presented in this work demonstrate progressively stronger forms of physical preservation. ECE reconstructions recover the evolving structure of a spatially ordered temperature profile across isolated and contiguous missing regions. BES reconstruction retains inter-channel coherence in cases where local interpolation can impose artificial correlation. Most importantly, independently trained predictors and a turbulence-inference model can use HELIOS-completed inputs to maintain ELM-onset discrimination, H-mode evidence and spatially and spectrally organized turbulence information. In these tests, agreement is judged not only by the generated measurement but also by the physical quantities inferred from it. This shifts the scientific criterion from visually plausible imputation toward the retention of meaningful constraints on plasma behavior.

The coupling to neural stitching illustrates an emerging role for generative foundation models as components of a physics-simulation workflow. HELIOS produces conditional diagnostic trajectories consistent with an observed experimental context; a separate, physics-conditioned model maps those trajectories to turbulence quantities at requested radial locations. Because the two models are independently trained, the result demonstrates modular reuse of generated information without end-to-end optimization. The same principle could allow future generative and analysis components to exchange additional physical-state estimates, with spatially resolved turbulence serving as one such form of conditioning information. This perspective treats a measurement foundation model as a reusable interface between heterogeneous observations and specialized plasma calculations.

The available experimental context remains an essential part of that interface. The particularly difficult whole-family BES and ECEI tests show that some local fluctuations cannot be inferred uniquely from other measurements. While HELIOS currently performs retrospective imputation using both preceding and subsequent observations, the downstream ELM predictor relies on historical measurements to infer an impending instability. Future work will extend HELIOS toward causal or limited-latency diagnostic generation, enabling its integration with predictive models operating at longer forecasting horizons. Additionally, future development can combine uncertainty-aware conditional generation with cross-device evaluation \cite{joung2026explainable} and feedback from inferred physical fields. The results reported here establish the experimental basis for that progression: flexible any-to-any measurement generation can keep not only signal shape, but physical relationships and be subsequently used for prospective plasma-state forecasting needed by independent models of fusion-plasma behavior under incomplete measurements.

\section{Methods}
\label{sec:method}
\subsection{DIII-D multi-diagnostic event database}

The database used in this work extends historical DIII-D measurements used for ELM-onset discrimination and spatiotemporal forecasting \cite{joung2024elmnet,samaddar2025spatiotemporal,joung2026explainable}, drawing on complementary diagnostics installed on DIII-D \cite{boivin2005diii}. We analyze 3651 synchronized ELM events recorded by a total of 276 channels.

Beam emission spectroscopy (BES) detects localized density fluctuations through the intensity of light emitted by injected neutral-beam atoms; the 64 BES channels form an $8\times8$ radial--poloidal array near the outboard pedestal and are sampled at 1~MHz \cite{mckee1999beam,mckee2010widefield}. Six filterscope (FS) channels monitor line-integrated $D_\alpha$ light emission along selected viewing chords, providing an optical signature of edge-plasma and ELM-related emission dynamics \cite{colchin2003filterscope,herfindal2024calibration}. Forty electron cyclotron emission (ECE) radiometer channels measure the temporal evolution of electron temperature at radially ordered positions near the midplane \cite{truong2014high}, while the 160 electron cyclotron emission imaging (ECEI) channels included in the dataset capture two-dimensional electron-temperature fluctuation structure in the radial--poloidal plane \cite{tobias2010commissioning}. The remaining measurements comprise plasma current $I_p$, toroidal magnetic field $B_t$, one radial interferometer chord and three vertical interferometer chords; the interferometer signals provide line-integrated electron-density information, whereas $I_p$ and $B_t$ characterize the global magnetic operating state \cite{boivin2005diii}. 

Each time sample is represented by
\begin{equation}
\mathbf{x}(t)=\left[x_1(t),x_2(t),\ldots,x_D(t)\right],\qquad D=276.
\end{equation}
The measurements include local density and electron-temperature fluctuations, spatially ordered temperature profiles, visible emission, line-integrated electron density and global magnetic context. Event selection follows the original DIII-D source-database criteria for current flat-top duration, beam power and compatible BES viewing geometry.

All measurements are aligned to the 1~$\mu$s BES time grid. Event windows extend approximately 11--21~ms around the ELM burst, and a randomly selected 5120~$\mu$s segment is used for training. Across all ELM events, the assembled dataset comprises approximately 57 million synchronized time steps across 276 diagnostic channels, prior to the extraction of shorter segments for model training. The data are split by event into training (80\%), validation (10\%) and testing (10\%); the held-out test set contains 366 events. Training and test completion are performed with masks that identify the unavailable samples or channels while preserving the remaining observed context.

\subsection{Self-supervised flow matching and diagnostic conditioning}

HELIOS, a flow matching model, represents the joint distribution of synchronized multi-modal diagnostic trajectories with a flow-matching generative model \cite{lipman2023flow,tong2024improving}. The continuous generative formulation builds on normalizing flows, stochastic interpolants and score-based stochastic generation \cite{papamakarios2021normalizing,albergo2023stochastic,song2020score}. Let $X\in\mathbb{R}^{K}$ be a vectorized multi-diagnostic example, let $\epsilon\sim\mathcal{N}(0,I_K)$ be a Gaussian source sample and let $\tau\in[0,1]$ denote the flow matching time. The objective of flow matching is to transport samples $\epsilon$ to the complex data distribution $p_X$. This is done using a time-dependent vector field $u(.;.) : \mathbb{R}^K \times [0,1] \rightarrow \mathbb{R}^K$ that defines the ordinary differential equation (ODE),
\begin{equation}\label{eq:vec_field}
    \frac{d X_\tau}{d\tau} = u(X_\tau;\tau); X_0 = \epsilon
\end{equation}
where $X_\tau$ is the solution of the ODE in Eq.~\ref{eq:vec_field}, and $X_1 = X \sim p_X$. However, the true vector field $u(.;.)$ is unknown for most complex real-world datasets. Therefore, we construct a ``ground-truth'' vector field by defining a flow $X_\tau$ given random samples $(X, \epsilon) \sim p_{\epsilon,X}$, which is the joint distribution of the data and the source samples fixed before training. Following \cite{liu2022flow}, the flow path is defined as:
\begin{equation}
X_{\tau}=\tau X+(1-\tau)\epsilon,
\end{equation}
with target velocity $u(X_\tau;\tau)=X-\epsilon$. The learned velocity field $v_\theta(.;.)$ minimizes
\begin{equation}\label{eq:loss}
\mathcal{L}_{\mathrm{FM}}=\mathbb{E}_{X,X_\tau,\epsilon,\tau}\left[\big\|v_\theta(X_\tau;\tau)-(X-\epsilon)\big\|_2^2\right].
\end{equation}

The key modeling choices in flow matching are the neural network model for the vector field $v_\theta(.;.)$ and the joint distribution of the source and target samples $p_{\epsilon,X}$. Following \cite{liu2022flow, tong2024improving}, we set $p_{\epsilon,X} = p_\epsilon \times p_X$, and independently sample $X$ from the training data and $\epsilon$ from $N(0,I_K)$. The optimal vector field $v_{\theta^*}(.;.)$ induced flow $X^*_\tau \sim p^*_{X_\tau}$ is guaranteed (shown in theoretical analysis of \cite{liu2022flow, tong2020trajectorynet}) to match the true flow $X_\tau \sim p_{X_\tau}$, almost surely.

Following the diffusion transformer \cite{Peebles_2023_ICCV}, we adopt a transformer model for the learned vector field $v_\theta (.;.)$. The transformer model takes noisy time sequences $X_\tau$ and the noise level $\tau$ as input and predicts the target vector field $(X-\epsilon)$ for denoising the sequences. Following the time-series foundation models \cite{pmlr-v235-woo24a, ICLR2025_d09820e2}, we use local temporal patches to tokenize the multi-diagnostic sequences. Fig.~\ref{fig:architecture} describes the HELIOS denoising transformer backbone architecture. Temporal trajectories are segmented into patches, tokenized and combined with patch-position and diagnostic-identity embeddings before processing by transformer blocks. The resulting field describes how noise-initialized multi-diagnostic trajectories evolve toward the measurement distribution. The model is trained to minimize the self-supervised learning loss Eq.~\ref{eq:loss}, to learn the joint measurement representation rather than separately for each desired target diagnostic. Tab.~\ref{tab:hyperparams} describes the key hyperparameters for HELIOS training and their values used in this study.

For conditional completion, define a binary mask $m$ with ones at missing locations and zeros at observed locations. The observed part of the example is $X_{\mathrm{obs}}=(1-m)\odot X$. We use an inpainting-style conditional sampler, related to conditional diffusion reconstruction \cite{lugmayr2022repaint}. Beginning with $X_0=\epsilon$, the missing elements follow the learned velocity field while the observed elements are projected onto their known flow path. With step size $h=1/n_{\mathrm{ode}}$,
\begin{align}
X^{\mathrm{miss}}_{\tau+h} &= X_\tau+h\,v_{\hat\theta}(X_\tau,\tau),\\
X^{\mathrm{obs}}_{\tau+h} &= (\tau+h)X_{\mathrm{obs}}+[1-(\tau+h)]\epsilon,\\
X_{\tau+h} &= (1-m)\odot X^{\mathrm{obs}}_{\tau+h}+m\odot X^{\mathrm{miss}}_{\tau+h}.
\end{align}
The final missing entries in $X_1$ yield the generated measurement values. Because observed channels can be changed by the mask at inference time, a single trained model supports within-diagnostic channel completion, contiguous missing segments and complete-family cross-diagnostic generation. We set $n_{ode} = 100$ for all our experiments.

\subsection{Masked-Autoencoder}
\label{sec:MAE}
We follow FusionMAE \cite{yang2026fusionmae} for the baseline masked autoencoder (MAE) architecture. Rather than tokenizing along patches as in HELIOS, the MAE treats each of the $D=276$ diagnostic channels in $X$ as a single token, so that the full 5120~$\mu$s training segment for channel $d$ is first linearly embedded into a $d_{\mathrm{model}}$-dimensional vector and combined with a sinusoidal positional encoding indexed by channel identity. A fraction $r=0.25$ of the available channels are randomly masked and replaced by a learned mask token, in addition to channels that are unavailable for a given event; the resulting sequence of $D$ channel tokens is processed by a stack of transformer encoder blocks and compressed into a single global latent embedding $Z\in\mathbb{R}^{256}$. The decoder expands $Z$ back into $D$ channel tokens, refines them with transformer blocks, and reconstructs each channel's trajectory with a final cross-attention layer in which the channel positional encodings serve as queries over the decoder tokens.

Each channel $d$ is assigned a reconstruction weight $w_d\in\{0,0.2,1\}$: $w_d=1$ for channels masked at random, $w_d=0.2$ for channels that remain available and unmasked, and $w_d=0$ for channels unavailable for the event. The MAE is trained to minimize the weighted reconstruction loss
\begin{equation}\label{eq:mae-loss}
\mathcal{L}_{\mathrm{MAE}}=\frac{\sum_{d=1}^{D} w_d \left\lVert \hat{X}_d - X_d \right\rVert_2^2}{\sum_{d=1}^{D} w_d},
\end{equation}
where $X_d$ and $\hat{X}_d$ denote the measured and reconstructed trajectories for channel $d$. Weighting masked channels most heavily directs capacity toward genuine reconstruction from context while still regularizing the embedding on observed channels. Tab.~\ref{tab:hyperparams} describes the key hyperparameter values for MAE training. These values match the number of trainable parameters, $\sim 450$M, in HELIOS.

\subsection{Within- and cross-diagnostic recoverability}

The comparisons in Fig.~\ref{fig:global}b distinguish two conditioning regimes. In the within-diagnostic test, 50\% of selected diagnostic channels are masked while other channels and diagnostic families remain available. In the cross-diagnostic test, all channels of one family are removed and reconstructed from the other families. Agreement is expressed by the Pearson correlation $r$ between reconstructed and measured masked samples. The four marker types identify BES, FS, ECE and ECEI, and the same masking definitions are used for HELIOS and the MAE comparison. The recoverability plane places complete-family masking on its horizontal axis and 50\% within-family masking on its vertical axis. These are independent masking experiments, not simultaneously applied masks. Extended Data Fig.~\ref{fig:masking} additionally reports random missing fractions of 10, 20, 50 and 80\% and recovery under whole-family masking. In each case correlation is computed on masked entries, isolating reconstruction performance from values passed through unchanged.

\subsection{ECE profile reconstruction}
\label{sec:ece-profile}

The ECE study masks each of the 40 channels in turn, with each missing-channel trajectory reconstructed independently from the other ECE channels and remaining diagnostics. The displayed three-channel overlay in Fig.~\ref{fig:ece}a is therefore a composite of three separate single-channel missingness experiments. For each trial, the remaining 39 ECE channels and other available diagnostics are retained as conditioning information; the time coordinate is relative to the ELM onset at $t=0$. Comparators are the masked-autoencoder baseline and instantaneous linear interpolation along the ordered ECE channel axis. If $q_m$ is missing at time $t$, the interpolation is
\begin{equation}
\widehat{\widetilde T}^{\,\mathrm{lin}}_{e,q_m}(t)=\left.\mathcal{I}_q\!\left(\{q,\widetilde T_{e,q}(t):m_q(t)=0\}\right)\right|_{q=q_m},
\end{equation}
where, $\widetilde{T}_{e,q}(t)$ denote the ECE signal, $m_q(t)$ is the binary mask,  $\mathcal{I}_q$ denotes linear interpolation between observed channel positions for channel $q$. Reconstruction errors are computed on masked samples as RMSE relative to the measured ECE trace. A separate contiguous-mask test removes channels 7--11 simultaneously, and the channelwise RMSE is evaluated across the withheld five-channel region.

\subsection{BES cross-spectral reconstruction}
\label{sec:cross-spec}

Ten per cent of the 64 BES channels are randomly masked and inferred by HELIOS, MAE or a local spatial-interpolation baseline. For interpolation, samples are estimated along the poloidal direction within the same radial column; only masked elements are replaced. 
Each reconstructed channel is paired with the observed comparison channel identified in the corresponding array inset; its cross-spectral quantities are compared against those of the original measured channel pair. Although Fig.~\ref{fig:bes}a displays spectra across a wider frequency interval for illustration, the reported aggregate errors are evaluated within the stated 0--50~kHz band.

For a reconstructed BES channel $x(t)$ and a neighboring measured channel $y(t)$, Welch-averaged Fourier coefficients $X_k(f)$ and $Y_k(f)$ define the cross-spectral density
\begin{equation}
S_{xy}(f)=\left\langle X_k(f)Y_k^*(f)\right\rangle_k.
\end{equation}
We compute log cross-power $P_{xy}(f)=10\log_{10}(|S_{xy}(f)|+\epsilon)$, cross phase $\phi_{xy}(f)=\arg S_{xy}(f)$ and magnitude-squared coherence
\begin{equation}
\gamma^2_{xy}(f)=\frac{|S_{xy}(f)|^2}{S_{xx}(f)S_{yy}(f)}.
\end{equation}
Absolute log-cross-power error, circular phase error and absolute coherence error are evaluated against the corresponding observed-channel pair and averaged over the pre-ELM 0--50~kHz band. Distributions over the evaluated channels and events provide the summaries in Fig.~\ref{fig:bes}b.

\subsection{Independent ELM and confinement-state inference}

The ELM-onset predictor is a compact fully connected neural classifier trained independently of HELIOS on labeled BES-related event windows drawn from the same event database. The downstream test probes previously established core-edge physics information in ELM instability forecasting and confinement-state evidence rather than retraining the generative model on these labels \cite{joung2026explainable,gill2024real_confinement,fenstermacher2025progress}. Training targets identify early pre-ELM, immediately pre-ELM and post-ELM intervals with the respective target values 0.5, 1 and 0. The targets are predicted by the classifier from a $48 \mu$s history of the input signals. Input samples at inference are the original measurements, zero-filled missing measurements, or the same masked inputs completed by HELIOS or MAE. We evaluate BES-family removal, FS-family removal and their simultaneous removal, and report area under the receiver-operating-characteristic curve (AUROC) under the same prediction protocol. To assess spectral information in BES alone, separate band-limited BES inputs are constructed from the 15 low/high cutoff combinations shown in Fig.~\ref{fig:downstream_elm}c. Their corresponding original-input and reconstructed-input AUROCs are compared across passbands. The band-pass grid combines low cutoffs of 2.5, 5 and 10~kHz with high cutoffs of 15, 20, 30, 40 and 50~kHz. For the parity representation, original-input AUROC is the horizontal coordinate and completed-input AUROC the vertical coordinate; the chance reference is 0.5.

The independent confinement classifier has four output classes: L-mode, H-mode, QH-mode and wide-pedestal QH-mode \cite{gill2024real_confinement}. For Fig.~\ref{fig:downstream_elm}e, the fixed classifier is evaluated on H-mode events in the HELIOS evaluation database. We summarize its H-mode evidence by the maximum score in a 5-ms interval and compare the complete and completed-input scores by distributions, paired deviations, threshold-acceptance curves and empirical cumulative distributions. This evaluation is designed to probe preservation of H-mode information in the completed BES signals. The paired error-difference histogram uses $|s_{\mathrm{MAE}}-s_{\mathrm{orig}}|-|s_{\mathrm{HELIOS}}-s_{\mathrm{orig}}|$, so positive values correspond to smaller deviation of the HELIOS evidence from the original-input evidence.

\subsection{Neural stitching of turbulence with completed ECE inputs}

The generator-to-stitching connection is evaluated as a frozen sequential transfer of measurement information, not as an autonomous plasma time integrator; related studies of learned dynamical surrogates and validated gyrokinetics provide broader context \cite{cao2024latent,hofler2025gene}.

Neural stitching is an independently developed physics-conditioned model for estimating localized turbulence quantities as a function of a requested spatial coordinate from global plasma context and available diagnostics \cite{joungSubmittedRadialResolutionEnhancement}. Here, its conditioning variables include equilibrium and actuator quantities, magnetic and coil-current information, the 40-channel ECE profile, and normalized flux coordinate $\rho$. At each requested $\rho$, the network returns seven turbulence descriptors: fluctuation velocity $v_{\mathrm{turb}}$, mean poloidal wavenumber $\bar{k}_\theta$, relative density-fluctuation amplitude $\widetilde n/n$ and four band-averaged coherence outputs over 50--200~kHz. The neural-stitching model is held fixed throughout this study and is not trained on HELIOS outputs.

We evaluate four versions of the ECE input: observed ECE, HELIOS-completed ECE, MAE-completed ECE and ECE restored by linear interpolation. All non-ECE stitching inputs, the coordinate $\rho$ and the trained network weights are identical across those comparisons. We first calculate the time mean and standard deviation of the inferred outputs within a representative ELM event at each $\rho$ and compare the radial structures. Four coherence-band outputs are also plotted at selected radii to compare their frequency dependence. The three radial coordinates plotted in the representative comparison are $\rho=0.790$, 0.850 and 0.943. Each coherence result represents an average over a frequency band rather than a densely sampled spectrum. The radial-profile error bars describe variability over the representative event window. Across the evaluation cases, outputs from completed ECE are compared with the corresponding outputs from observed ECE in parity plots and by RMSE for all seven variables. The observed-ECE stitching response supplies the computational reference in these metrics. The evaluated statistical set includes multiple shots and temporal samples; the RMSE uses stitching outputs obtained with observed ECE as the reference, rather than an independently measured turbulence ground truth at every reconstructed radius. The model pipeline used for the quantitative figures is HELIOS to stitching; the schematic return path in Fig.~\ref{fig:downstream_stitching}a represents a possible future extension in which inferred turbulence fields are supplied as additional physical context to a generative model.

\backmatter

\bmhead{Acknowledgements}
This material is based upon work supported by the D\rom{3}-D National Fusion Facility, a DOE Office of Science user facility. This research used resources of the National Energy Research Scientific Computing Center, a U.S. Department of Energy Office of Science User Facility located at Lawrence Berkeley National Laboratory, the computational resources of
the Argonne Leadership Computing Facility, and the Laboratory
Computing Resource Center (LCRC) at Argonne National Laboratory. 

\bmhead{Funding}
This research was supported by the Scientific Discovery through Advanced Computing (SciDAC) program, specifically Center for Edge of Tokamak OPtimization (CETOP), under Award Number DE-AC02-09CH11466. This research used resources of the National Energy Research Scientific Computing Center (NERSC), a U.S. Department of Energy Office of Science User Facility located at Lawrence Berkeley National Laboratory, operated under Contract No. DE-AC02-05CH11231 using NERSC Award FES-ERCAP0026282, and the computational resources of
the Argonne Leadership Computing Facility, a DOE Office of Science User
Facility supported under Contract DE-AC02-06CH11357, and the Laboratory
Computing Resource Center (LCRC) at Argonne National Laboratory. This work is supported by the U.S. Department of Energy, Office of Science, Office of Fusion Energy Sciences, using the D\rom{3}-D National Fusion Facility, a DOE Office of Science user facility, under Award(s) DE-FC02-04ER54698, DE-SC0021157, DE-SC0001288, DE-SC0020287, and DE-FG02-08ER54999. \\

\bmhead{Author contributions}
Conceptualization: A.S., S.M., S.J., C.H., F.E.
Methodology: A.S., S.M., S.J., Z.D., F.E.
Software: A.S., S.M., S.J.
Investigation: A.S., S.M., S.J., C.H., D.R.S., Z.D., Q.G., F.E.
Visualization: A.S., S.J.
Supervision: A.S., S.M., S.J., C.H., D.R.S., F.E.
Writing-—original draft: A.S., S.J.
Writing—-review \& editing: A.S., S.J., F.E

\bmhead{Data availability}
The data that support the findings of this study are available from the corresponding author upon request.

\bmhead{Code availability}
The codebase to reproduce the findings of this study is available from the corresponding author upon request. 


\bmhead{Competing interests}
I declare that the authors have no competing interests as defined by Nature Portfolio, or other interests that might be perceived to influence the results and/or discussion reported in this paper.

\bmhead{Disclaimer} This report was prepared as an account of work sponsored by an agency of the United States Government. Neither the United States Government nor any agency thereof, nor any of their employees, makes any warranty, express or implied, or assumes any legal liability or responsibility for the accuracy, completeness, or usefulness of any information, apparatus, product, or process disclosed, or represents that its use would not infringe privately owned rights. Reference herein to any specific commercial product, process, or service by trade name, trademark, manufacturer, or otherwise does not necessarily constitute or imply its endorsement, recommendation, or favoring by the United States Government or any agency thereof. The views and opinions of authors expressed herein do not necessarily state or reflect those of the United States Government or any agency thereof.

\bibliography{references, gen_model}


\begin{thebibliography}{54}
\ifx \bisbn   \undefined \def \bisbn  #1{ISBN #1}\fi
\ifx \binits  \undefined \def \binits#1{#1}\fi
\ifx \bauthor  \undefined \def \bauthor#1{#1}\fi
\ifx \batitle  \undefined \def \batitle#1{#1}\fi
\ifx \bjtitle  \undefined \def \bjtitle#1{#1}\fi
\ifx \bvolume  \undefined \def \bvolume#1{\textbf{#1}}\fi
\ifx \byear  \undefined \def \byear#1{#1}\fi
\ifx \bissue  \undefined \def \bissue#1{#1}\fi
\ifx \bfpage  \undefined \def \bfpage#1{#1}\fi
\ifx \blpage  \undefined \def \blpage #1{#1}\fi
\ifx \burl  \undefined \def \burl#1{\textsf{#1}}\fi
\ifx \doiurl  \undefined \def \doiurl#1{\url{https://doi.org/#1}}\fi
\ifx \betal  \undefined \def \betal{\textit{et al.}}\fi
\ifx \binstitute  \undefined \def \binstitute#1{#1}\fi
\ifx \binstitutionaled  \undefined \def \binstitutionaled#1{#1}\fi
\ifx \bctitle  \undefined \def \bctitle#1{#1}\fi
\ifx \beditor  \undefined \def \beditor#1{#1}\fi
\ifx \bpublisher  \undefined \def \bpublisher#1{#1}\fi
\ifx \bbtitle  \undefined \def \bbtitle#1{#1}\fi
\ifx \bedition  \undefined \def \bedition#1{#1}\fi
\ifx \bseriesno  \undefined \def \bseriesno#1{#1}\fi
\ifx \blocation  \undefined \def \blocation#1{#1}\fi
\ifx \bsertitle  \undefined \def \bsertitle#1{#1}\fi
\ifx \bsnm \undefined \def \bsnm#1{#1}\fi
\ifx \bsuffix \undefined \def \bsuffix#1{#1}\fi
\ifx \bparticle \undefined \def \bparticle#1{#1}\fi
\ifx \barticle \undefined \def \barticle#1{#1}\fi
\bibcommenthead
\ifx \bconfdate \undefined \def \bconfdate #1{#1}\fi
\ifx \botherref \undefined \def \botherref #1{#1}\fi
\ifx \url \undefined \def \url#1{\textsf{#1}}\fi
\ifx \bchapter \undefined \def \bchapter#1{#1}\fi
\ifx \bbook \undefined \def \bbook#1{#1}\fi
\ifx \bcomment \undefined \def \bcomment#1{#1}\fi
\ifx \oauthor \undefined \def \oauthor#1{#1}\fi
\ifx \citeauthoryear \undefined \def \citeauthoryear#1{#1}\fi
\ifx \endbibitem  \undefined \def \endbibitem {}\fi
\ifx \bconflocation  \undefined \def \bconflocation#1{#1}\fi
\ifx \arxivurl  \undefined \def \arxivurl#1{\textsf{#1}}\fi
\csname PreBibitemsHook\endcsname

\bibitem[\protect\citeauthoryear{Hutchinson}{2002}]{hutchinson2002principles}
\begin{barticle}
\bauthor{\bsnm{Hutchinson}, \binits{I.H.}}:
\batitle{Principles of plasma diagnostics}.
\bjtitle{Plasma Physics and Controlled Fusion}
\bvolume{44}(\bissue{12}),
\bfpage{2603}--\blpage{2603}
(\byear{2002})
\end{barticle}
\endbibitem

\bibitem[\protect\citeauthoryear{Bishop et~al.}{1995}]{Bishop10.1162}
\begin{barticle}
\bauthor{\bsnm{Bishop}, \binits{C.M.}},
\bauthor{\bsnm{Haynes}, \binits{P.S.}},
\bauthor{\bsnm{Smith}, \binits{M.E.U.}},
\bauthor{\bsnm{Todd}, \binits{T.N.}},
\bauthor{\bsnm{Trotman}, \binits{D.L.}}:
\batitle{Real-time control of a tokamak plasma using neural networks}.
\bjtitle{Neural Computation}
\bvolume{7}(\bissue{1}),
\bfpage{206}--\blpage{217}
(\byear{1995})
\end{barticle}
\endbibitem

\bibitem[\protect\citeauthoryear{{Strait, E J}}{2006}]{Strait:2006kh}
\begin{barticle}
\bauthor{\bsnm{{Strait, E J}}}:
\batitle{{Magnetic diagnostic system of the DIII-D tokamak}}.
\bjtitle{Review of Scientific Instruments}
\bvolume{77}(\bissue{2}),
\bfpage{023502}--\blpage{15}
(\byear{2006})
\end{barticle}
\endbibitem

\bibitem[\protect\citeauthoryear{McKee et~al.}{1999}]{mckee1999beam}
\begin{barticle}
\bauthor{\bsnm{McKee}, \binits{G.}},
\bauthor{\bsnm{Ashley}, \binits{R.}},
\bauthor{\bsnm{Durst}, \binits{R.}},
\bauthor{\bsnm{Fonck}, \binits{R.}},
\bauthor{\bsnm{Jakubowski}, \binits{M.}},
\bauthor{\bsnm{Tritz}, \binits{K.}},
\bauthor{\bsnm{Burrell}, \binits{K.}},
\bauthor{\bsnm{Greenfield}, \binits{C.}},
\bauthor{\bsnm{Robinson}, \binits{J.}}:
\batitle{The beam emission spectroscopy diagnostic on the diii-d tokamak}.
\bjtitle{Review of Scientific Instruments}
\bvolume{70}(\bissue{1}),
\bfpage{913}--\blpage{916}
(\byear{1999})
\end{barticle}
\endbibitem

\bibitem[\protect\citeauthoryear{Tobias et~al.}{2010}]{tobias2010commissioning}
\begin{barticle}
\bauthor{\bsnm{Tobias}, \binits{B.}},
\bauthor{\bsnm{Domier}, \binits{C.W.}},
\bauthor{\bsnm{Liang}, \binits{T.}},
\bauthor{\bsnm{Kong}, \binits{X.}},
\bauthor{\bsnm{Yu}, \binits{L.}},
\bauthor{\bsnm{Xie}, \binits{Y.}},
\bauthor{\bsnm{Luhmann}, \binits{N.C.}},
\bauthor{\bsnm{Nazikian}, \binits{R.}},
\bauthor{\bsnm{Spong}, \binits{D.A.}},
\bauthor{\bsnm{Heidbrink}, \binits{W.W.}}, \betal:
\batitle{Commissioning of electron cyclotron emission imaging instrument on the {DIII-D} tokamak and first data}.
\bjtitle{Review of Scientific Instruments}
\bvolume{81}(\bissue{10}),
\bfpage{10}--\blpage{928}
(\byear{2010})
\doiurl{10.1063/1.3460456}
\end{barticle}
\endbibitem

\bibitem[\protect\citeauthoryear{Boivin et~al.}{2005}]{boivin2005diii}
\begin{barticle}
\bauthor{\bsnm{Boivin}, \binits{R.}},
\bauthor{\bsnm{Luxon}, \binits{J.}},
\bauthor{\bsnm{Austin}, \binits{M.}},
\bauthor{\bsnm{Brooks}, \binits{N.}},
\bauthor{\bsnm{Burrell}, \binits{K.}},
\bauthor{\bsnm{Doyle}, \binits{E.}},
\bauthor{\bsnm{Fenstermacher}, \binits{M.}},
\bauthor{\bsnm{Gray}, \binits{D.}},
\bauthor{\bsnm{Groth}, \binits{M.}},
\bauthor{\bsnm{Hsieh}, \binits{C.-L.}}, \betal:
\batitle{Diii-d diagnostic systems}.
\bjtitle{Fusion Science and Technology}
\bvolume{48}(\bissue{2}),
\bfpage{834}--\blpage{851}
(\byear{2005})
\end{barticle}
\endbibitem

\bibitem[\protect\citeauthoryear{Joung et~al.}{2020}]{joung2020deep}
\begin{barticle}
\bauthor{\bsnm{Joung}, \binits{S.}},
\bauthor{\bsnm{Kim}, \binits{J.}},
\bauthor{\bsnm{Kwak}, \binits{S.}},
\bauthor{\bsnm{Bak}, \binits{J.G.}},
\bauthor{\bsnm{Lee}, \binits{S.G.}},
\bauthor{\bsnm{Han}, \binits{H.S.}},
\bauthor{\bsnm{Kim}, \binits{H.S.}},
\bauthor{\bsnm{Lee}, \binits{G.}},
\bauthor{\bsnm{Kwon}, \binits{D.}},
\bauthor{\bsnm{Ghim}, \binits{Y.-c.}}:
\batitle{Deep neural network {Grad-Shafranov} solver constrained with measured magnetic signals}.
\bjtitle{Nuclear Fusion}
\bvolume{60}(\bissue{1}),
\bfpage{016034}
(\byear{2020})
\doiurl{10.1088/1741-4326/ab555f}
\end{barticle}
\endbibitem

\bibitem[\protect\citeauthoryear{Nouailletas et~al.}{2012}]{Nouailletas:2012ho}
\begin{barticle}
\bauthor{\bsnm{Nouailletas}, \binits{R.}},
\bauthor{\bsnm{Moreau}, \binits{P.}},
\bauthor{\bsnm{Bremond}, \binits{S.}}:
\batitle{{A generic method for real time detection of magnetic sensor failure on tokamaks}}.
\bjtitle{Fusion Engineering and Design}
\bvolume{87}(\bissue{3}),
\bfpage{289}--\blpage{297}
(\byear{2012})
\end{barticle}
\endbibitem

\bibitem[\protect\citeauthoryear{Joung et~al.}{2018}]{Joung:2018ju}
\begin{barticle}
\bauthor{\bsnm{Joung}, \binits{S.}},
\bauthor{\bsnm{Kim}, \binits{J.}},
\bauthor{\bsnm{Kwak}, \binits{S.}},
\bauthor{\bsnm{Park}, \binits{K.-r.}},
\bauthor{\bsnm{Hahn}, \binits{S.H.}},
\bauthor{\bsnm{Han}, \binits{H.S.}},
\bauthor{\bsnm{Kim}, \binits{H.S.}},
\bauthor{\bsnm{Bak}, \binits{J.G.}},
\bauthor{\bsnm{Lee}, \binits{S.G.}},
\bauthor{\bsnm{Ghim}, \binits{Y.c.}}:
\batitle{{Imputation of faulty magnetic sensors with coupled Bayesian and Gaussian processes to reconstruct the magnetic equilibrium in real time}}.
\bjtitle{Review of Scientific Instruments}
\bvolume{89}(\bissue{10}),
\bfpage{10}--\blpage{106}
(\byear{2018})
\end{barticle}
\endbibitem

\bibitem[\protect\citeauthoryear{Rea et~al.}{2019}]{rea2019disruption}
\begin{barticle}
\bauthor{\bsnm{Rea}, \binits{C.}},
\bauthor{\bsnm{Montes}, \binits{K.J.}},
\bauthor{\bsnm{Erickson}, \binits{K.G.}},
\bauthor{\bsnm{Granetz}, \binits{R.S.}},
\bauthor{\bsnm{Tinguely}, \binits{R.A.}}:
\batitle{A real-time machine learning-based disruption predictor in {DIII-D}}.
\bjtitle{Nuclear Fusion}
\bvolume{59}(\bissue{9}),
\bfpage{096016}
(\byear{2019})
\doiurl{10.1088/1741-4326/ab28bf}
\end{barticle}
\endbibitem

\bibitem[\protect\citeauthoryear{Churchill et~al.}{2020}]{churchill2020deep}
\begin{botherref}
\oauthor{\bsnm{Churchill}, \binits{R.}},
\oauthor{\bsnm{Tobias}, \binits{B.}},
\oauthor{\bsnm{Zhu}, \binits{Y.}},
\oauthor{\bsnm{team}, \binits{D.-D.}}, et al.:
Deep convolutional neural networks for multi-scale time-series classification and application to tokamak disruption prediction using raw, high temporal resolution diagnostic data.
Physics of Plasmas
\textbf{27}(6)
(2020)
\end{botherref}
\endbibitem

\bibitem[\protect\citeauthoryear{Joung et~al.}{2023}]{joung2023gs}
\begin{barticle}
\bauthor{\bsnm{Joung}, \binits{S.}},
\bauthor{\bsnm{Ghim}, \binits{Y.-C.}},
\bauthor{\bsnm{Kim}, \binits{J.}},
\bauthor{\bsnm{Kwak}, \binits{S.}},
\bauthor{\bsnm{Kwon}, \binits{D.}},
\bauthor{\bsnm{Sung}, \binits{C.}},
\bauthor{\bsnm{Kim}, \binits{D.}},
\bauthor{\bsnm{Kim}, \binits{H.-S.}},
\bauthor{\bsnm{Bak}, \binits{J.}},
\bauthor{\bsnm{Yoon}, \binits{S.}}:
\batitle{Gs-deepnet: mastering tokamak plasma equilibria with deep neural networks and the grad--shafranov equation}.
\bjtitle{Scientific Reports}
\bvolume{13}(\bissue{1}),
\bfpage{15799}
(\byear{2023})
\end{barticle}
\endbibitem

\bibitem[\protect\citeauthoryear{Matos et~al.}{2020}]{matos2020classification}
\begin{barticle}
\bauthor{\bsnm{Matos}, \binits{F.}},
\bauthor{\bsnm{Menkovski}, \binits{V.}},
\bauthor{\bsnm{Felici}, \binits{F.}},
\bauthor{\bsnm{Pau}, \binits{A.}},
\bauthor{\bsnm{Jenko}, \binits{F.}}:
\batitle{Classification of tokamak plasma confinement states with convolutional recurrent neural networks}.
\bjtitle{Nuclear Fusion}
\bvolume{60}(\bissue{3}),
\bfpage{036022}
(\byear{2020})
\doiurl{10.1088/1741-4326/ab6c7a}
\end{barticle}
\endbibitem

\bibitem[\protect\citeauthoryear{Gill et~al.}{2024}]{gill2024real_confinement}
\begin{barticle}
\bauthor{\bsnm{Gill}, \binits{K.}},
\bauthor{\bsnm{Smith}, \binits{D.}},
\bauthor{\bsnm{Joung}, \binits{S.}},
\bauthor{\bsnm{Geiger}, \binits{B.}},
\bauthor{\bsnm{McKee}, \binits{G.}},
\bauthor{\bsnm{Zimmerman}, \binits{J.}},
\bauthor{\bsnm{Coffee}, \binits{R.}},
\bauthor{\bsnm{Jalalvand}, \binits{A.}},
\bauthor{\bsnm{Kolemen}, \binits{E.}}:
\batitle{Real-time confinement regime detection in fusion plasmas with convolutional neural networks and high-bandwidth edge fluctuation measurements}.
\bjtitle{Machine Learning: Science and Technology}
\bvolume{5}(\bissue{3}),
\bfpage{035015}
(\byear{2024})
\doiurl{10.1088/2632-2153/ad605e}
\end{barticle}
\endbibitem

\bibitem[\protect\citeauthoryear{Abbate et~al.}{2021}]{abbate2021data}
\begin{barticle}
\bauthor{\bsnm{Abbate}, \binits{J.}},
\bauthor{\bsnm{Conlin}, \binits{R.}},
\bauthor{\bsnm{Kolemen}, \binits{E.}}:
\batitle{Data-driven profile prediction for {DIII-D}}.
\bjtitle{Nuclear Fusion}
\bvolume{61}(\bissue{4}),
\bfpage{046027}
(\byear{2021})
\doiurl{10.1088/1741-4326/abe08d}
\end{barticle}
\endbibitem

\bibitem[\protect\citeauthoryear{Seo et~al.}{2021}]{seo2021feedforward}
\begin{barticle}
\bauthor{\bsnm{Seo}, \binits{J.}},
\bauthor{\bsnm{Na}, \binits{Y.-S.}},
\bauthor{\bsnm{Kim}, \binits{B.}},
\bauthor{\bsnm{Lee}, \binits{C.}},
\bauthor{\bsnm{Park}, \binits{M.}},
\bauthor{\bsnm{Park}, \binits{S.}},
\bauthor{\bsnm{Lee}, \binits{Y.}}:
\batitle{Feedforward beta control in the {KSTAR} tokamak by deep reinforcement learning}.
\bjtitle{Nuclear Fusion}
\bvolume{61}(\bissue{10}),
\bfpage{106010}
(\byear{2021})
\doiurl{10.1088/1741-4326/ac121b}
\end{barticle}
\endbibitem

\bibitem[\protect\citeauthoryear{Joung et~al.}{2024}]{joung2024elmnet}
\begin{barticle}
\bauthor{\bsnm{Joung}, \binits{S.}},
\bauthor{\bsnm{Smith}, \binits{D.R.}},
\bauthor{\bsnm{McKee}, \binits{G.}},
\bauthor{\bsnm{Yan}, \binits{Z.}},
\bauthor{\bsnm{Gill}, \binits{K.}},
\bauthor{\bsnm{Zimmerman}, \binits{J.}},
\bauthor{\bsnm{Geiger}, \binits{B.}},
\bauthor{\bsnm{Coffee}, \binits{R.}},
\bauthor{\bsnm{O'Shea}, \binits{F.H.}},
\bauthor{\bsnm{Jalalvand}, \binits{A.}},
\bauthor{\bsnm{Kolemen}, \binits{E.}}:
\batitle{Tokamak edge localized mode onset prediction with deep neural network and pedestal turbulence}.
\bjtitle{Nuclear Fusion}
\bvolume{64},
\bfpage{066038}
(\byear{2024})
\doiurl{10.1088/1741-4326/ad43fb}
\end{barticle}
\endbibitem

\bibitem[\protect\citeauthoryear{Jalalvand et~al.}{2025}]{jalalvand2025multimodal}
\begin{barticle}
\bauthor{\bsnm{Jalalvand}, \binits{A.}},
\bauthor{\bsnm{Kim}, \binits{S.}},
\bauthor{\bsnm{Seo}, \binits{J.}},
\bauthor{\bsnm{Hu}, \binits{Q.}},
\bauthor{\bsnm{Curie}, \binits{M.}},
\bauthor{\bsnm{Steiner}, \binits{P.}},
\bauthor{\bsnm{Nelson}, \binits{A.O.}},
\bauthor{\bsnm{Na}, \binits{Y.-S.}},
\bauthor{\bsnm{Kolemen}, \binits{E.}}:
\batitle{Multimodal super-resolution: discovering hidden physics and its application to fusion plasmas}.
\bjtitle{Nature Communications}
\bvolume{16},
\bfpage{8506}
(\byear{2025})
\doiurl{10.1038/s41467-025-63492-1}
\end{barticle}
\endbibitem

\bibitem[\protect\citeauthoryear{Bodnar et~al.}{2025}]{bodnar2025aurora}
\begin{barticle}
\bauthor{\bsnm{Bodnar}, \binits{C.}},
\bauthor{\bsnm{Bruinsma}, \binits{W.P.}},
\bauthor{\bsnm{Lucic}, \binits{A.}}, \betal:
\batitle{A foundation model for the earth system}.
\bjtitle{Nature}
\bvolume{641},
\bfpage{1180}--\blpage{1187}
(\byear{2025})
\doiurl{10.1038/s41586-025-09005-y}
\end{barticle}
\endbibitem

\bibitem[\protect\citeauthoryear{Zhu et~al.}{2026}]{zhu2026earth}
\begin{barticle}
\bauthor{\bsnm{Zhu}, \binits{X.X.}},
\bauthor{\bsnm{Xiong}, \binits{Z.}},
\bauthor{\bsnm{Wang}, \binits{Y.}}, \betal:
\batitle{On the foundations of earth foundation models}.
\bjtitle{Communications Earth and Environment}
\bvolume{7},
\bfpage{103}
(\byear{2026})
\doiurl{10.1038/s43247-025-03127-x}
\end{barticle}
\endbibitem

\bibitem[\protect\citeauthoryear{Yuan et~al.}{2026}]{yuan2026atomistic}
\begin{barticle}
\bauthor{\bsnm{Yuan}, \binits{E.C.-Y.}},
\bauthor{\bsnm{Liu}, \binits{Y.}},
\bauthor{\bsnm{Chen}, \binits{J.}}, \betal:
\batitle{Foundation models for atomistic simulation of chemistry and materials}.
\bjtitle{Nature Reviews Chemistry}
\bvolume{10},
\bfpage{212}--\blpage{230}
(\byear{2026})
\doiurl{10.1038/s41570-025-00793-5}
\end{barticle}
\endbibitem

\bibitem[\protect\citeauthoryear{Yang et~al.}{2026}]{yang2026fusionmae}
\begin{barticle}
\bauthor{\bsnm{Yang}, \binits{Z.}},
\bauthor{\bsnm{Yang}, \binits{Z.}},
\bauthor{\bsnm{Tian}, \binits{W.}},
\bauthor{\bsnm{Li}, \binits{J.}},
\bauthor{\bsnm{Sun}, \binits{X.}},
\bauthor{\bsnm{Zheng}, \binits{G.}},
\bauthor{\bsnm{Liu}, \binits{S.}},
\bauthor{\bsnm{Wu}, \binits{N.}},
\bauthor{\bsnm{Li}, \binits{R.}},
\bauthor{\bsnm{Xu}, \binits{Z.}},
\bauthor{\bsnm{Li}, \binits{B.}},
\bauthor{\bsnm{Shi}, \binits{Z.}},
\bauthor{\bsnm{Gao}, \binits{Z.}},
\bauthor{\bsnm{Chen}, \binits{W.}},
\bauthor{\bsnm{Ji}, \binits{X.}},
\bauthor{\bsnm{Xu}, \binits{M.}},
\bauthor{\bsnm{Zhong}, \binits{W.}}:
\batitle{{FusionMAE}, a self-supervised pretrained model to optimize and simplify diagnostic and control of fusion plasma}.
\bjtitle{Communications Physics}
(\byear{2026})
\doiurl{10.1038/s42005-026-02626-3}
\end{barticle}
\endbibitem

\bibitem[\protect\citeauthoryear{Boschi et~al.}{2026}]{boschi2026tokamind}
\begin{botherref}
\oauthor{\bsnm{Boschi}, \binits{T.}},
\oauthor{\bsnm{Loreti}, \binits{A.}},
\oauthor{\bsnm{Amorisco}, \binits{N.C.}},
\oauthor{\bsnm{Ordonez-Hurtado}, \binits{R.H.}},
\oauthor{\bsnm{Rousseau}, \binits{C.}},
\oauthor{\bsnm{Holt}, \binits{G.K.}},
\oauthor{\bsnm{Sz{\'e}kely}, \binits{E.}},
\oauthor{\bsnm{Whittle}, \binits{A.}},
\oauthor{\bsnm{Jackson}, \binits{S.}},
\oauthor{\bsnm{Agnello}, \binits{A.}},
\oauthor{\bsnm{Pamela}, \binits{S.}},
\oauthor{\bsnm{Pascale}, \binits{A.}},
\oauthor{\bsnm{Akers}, \binits{R.}},
\oauthor{\bsnm{Bernabe-Moreno}, \binits{J.}},
\oauthor{\bsnm{Alexandrov}, \binits{V.}},
\oauthor{\bsnm{Zayats}, \binits{M.}}:
{TokaMind}: A Multi-Modal Transformer Foundation Model for Tokamak Plasma Dynamics.
arXiv:2602.15084
(2026)
\end{botherref}
\endbibitem

\bibitem[\protect\citeauthoryear{Ji et~al.}{2026}]{ji2026gentoka}
\begin{botherref}
\oauthor{\bsnm{Ji}, \binits{Y.}},
\oauthor{\bsnm{Feng}, \binits{H.}},
\oauthor{\bsnm{Deng}, \binits{G.}},
\oauthor{\bsnm{Bian}, \binits{G.}},
\oauthor{\bsnm{Wang}, \binits{Y.}}, et al.:
A Generative Foundation Model for Multimodal Tokamak Tasks.
arXiv preprint arXiv:2611.08153
(2026).
\url{https://arxiv.org/abs/2611.08153}
\end{botherref}
\endbibitem

\bibitem[\protect\citeauthoryear{Hill}{1997}]{hill1997review}
\begin{barticle}
\bauthor{\bsnm{Hill}, \binits{D.N.}}:
\batitle{A review of {ELMs} in divertor tokamaks}.
\bjtitle{Journal of Nuclear Materials}
\bvolume{241},
\bfpage{182}--\blpage{198}
(\byear{1997})
\end{barticle}
\endbibitem

\bibitem[\protect\citeauthoryear{Loarte et~al.}{2003}]{loarte2003characteristics}
\begin{barticle}
\bauthor{\bsnm{Loarte}, \binits{A.}},
\bauthor{\bsnm{Saibene}, \binits{G.}},
\bauthor{\bsnm{Sartori}, \binits{R.}},
\bauthor{\bsnm{Campbell}, \binits{D.}},
\bauthor{\bsnm{Becoulet}, \binits{M.}},
\bauthor{\bsnm{Horton}, \binits{L.}},
\bauthor{\bsnm{Eich}, \binits{T.}},
\bauthor{\bsnm{Herrmann}, \binits{A.}},
\bauthor{\bsnm{Matthews}, \binits{G.}},
\bauthor{\bsnm{Asakura}, \binits{N.}}, \betal:
\batitle{Characteristics of type {I} {ELM} energy and particle losses in existing devices and their extrapolation to {ITER}}.
\bjtitle{Plasma Physics and Controlled Fusion}
\bvolume{45}(\bissue{9}),
\bfpage{1549}
(\byear{2003})
\end{barticle}
\endbibitem

\bibitem[\protect\citeauthoryear{Li et~al.}{2025}]{li2025elm}
\begin{barticle}
\bauthor{\bsnm{Li}, \binits{Z.}},
\bauthor{\bsnm{Diamond}, \binits{P.H.}},
\bauthor{\bsnm{Chen}, \binits{X.}}, \betal:
\batitle{Multi-scale interaction mechanism for edge-localized-mode suppression in the tokamak edge}.
\bjtitle{Nature Communications}
\bvolume{16},
\bfpage{11526}
(\byear{2025})
\doiurl{10.1038/s41467-025-66313-7}
\end{barticle}
\endbibitem

\bibitem[\protect\citeauthoryear{Yang et~al.}{2024}]{yang2024tokamak}
\begin{barticle}
\bauthor{\bsnm{Yang}, \binits{S.}},
\bauthor{\bsnm{Park}, \binits{J.-K.}},
\bauthor{\bsnm{Jeon}, \binits{Y.}}, \betal:
\batitle{Tailoring tokamak error fields to control plasma instabilities and transport}.
\bjtitle{Nature Communications}
\bvolume{15},
\bfpage{1275}
(\byear{2024})
\doiurl{10.1038/s41467-024-45454-1}
\end{barticle}
\endbibitem

\bibitem[\protect\citeauthoryear{Wang et~al.}{2025}]{wang2025tcv}
\begin{barticle}
\bauthor{\bsnm{Wang}, \binits{A.M.}},
\bauthor{\bsnm{Pau}, \binits{A.}},
\bauthor{\bsnm{Rea}, \binits{C.}}, \betal:
\batitle{Learning plasma dynamics and robust rampdown trajectories with predict-first experiments at tcv}.
\bjtitle{Nature Communications}
\bvolume{16},
\bfpage{8877}
(\byear{2025})
\doiurl{10.1038/s41467-025-63917-x}
\end{barticle}
\endbibitem

\bibitem[\protect\citeauthoryear{Wang et~al.}{2026}]{wang2026simulators}
\begin{barticle}
\bauthor{\bsnm{Wang}, \binits{H.}},
\bauthor{\bsnm{Wang}, \binits{Q.}},
\bauthor{\bsnm{Yuan}, \binits{C.}}, \betal:
\batitle{Learning missing physics from legacy simulators with alternating neural integrators}.
\bjtitle{Nature Communications}
\bvolume{17},
\bfpage{7877}
(\byear{2026})
\doiurl{10.1038/s41467-026-74002-2}
\end{barticle}
\endbibitem

\bibitem[\protect\citeauthoryear{Holcomb et~al.}{2024}]{holcomb2024diii}
\begin{barticle}
\bauthor{\bsnm{Holcomb}, \binits{C.}},
\bauthor{\bsnm{Team:}, \binits{D.-D.}},
\bauthor{\bsnm{Abbate}, \binits{J.}},
\bauthor{\bsnm{Abe}, \binits{A.}},
\bauthor{\bsnm{Abrams}, \binits{A.}},
\bauthor{\bsnm{Adebayo-Ige}, \binits{P.}},
\bauthor{\bsnm{Agabian}, \binits{S.}},
\bauthor{\bsnm{Ahmed}, \binits{S.}},
\bauthor{\bsnm{Aiba}, \binits{N.}},
\bauthor{\bsnm{Akcay}, \binits{N.}}, \betal:
\batitle{Diii-d research to provide solutions for iter and fusion energy}.
\bjtitle{Nuclear Fusion}
\bvolume{64}(\bissue{11}),
\bfpage{112003}
(\byear{2024})
\end{barticle}
\endbibitem

\bibitem[\protect\citeauthoryear{Wang et~al.}{2025}]{wang2025units}
\begin{barticle}
\bauthor{\bsnm{Wang}, \binits{C.}},
\bauthor{\bsnm{He}, \binits{S.}},
\bauthor{\bsnm{Luo}, \binits{S.}}, \betal:
\batitle{Integrating physical units into high-performance ai-driven scientific computing}.
\bjtitle{Nature Communications}
\bvolume{16},
\bfpage{3609}
(\byear{2025})
\doiurl{10.1038/s41467-025-58626-4}
\end{barticle}
\endbibitem

\bibitem[\protect\citeauthoryear{Wang et~al.}{2026}]{wang2026fundiff}
\begin{barticle}
\bauthor{\bsnm{Wang}, \binits{S.}},
\bauthor{\bsnm{Dou}, \binits{Z.}},
\bauthor{\bsnm{Shan}, \binits{S.}}, \betal:
\batitle{Fundiff: diffusion models over function spaces for physics-informed generative modeling}.
\bjtitle{Nature Communications}
\bvolume{17},
\bfpage{5749}
(\byear{2026})
\doiurl{10.1038/s41467-026-72292-0}
\end{barticle}
\endbibitem

\bibitem[\protect\citeauthoryear{Colchin et~al.}{2003}]{colchin2003filterscope}
\begin{barticle}
\bauthor{\bsnm{Colchin}, \binits{R.J.}},
\bauthor{\bsnm{Hillis}, \binits{D.L.}},
\bauthor{\bsnm{Maingi}, \binits{R.}},
\bauthor{\bsnm{Klepper}, \binits{C.C.}},
\bauthor{\bsnm{Brooks}, \binits{N.H.}}:
\batitle{The filterscope}.
\bjtitle{Review of Scientific Instruments}
\bvolume{74}(\bissue{3}),
\bfpage{2068}--\blpage{2070}
(\byear{2003})
\doiurl{10.1063/1.1537038}
\end{barticle}
\endbibitem

\bibitem[\protect\citeauthoryear{Herfindal et~al.}{2024}]{herfindal2024calibration}
\begin{barticle}
\bauthor{\bsnm{Herfindal}, \binits{J.L.}},
\bauthor{\bsnm{Unterberg}, \binits{E.A.}},
\bauthor{\bsnm{Davda}, \binits{K.M.}},
\bauthor{\bsnm{Garren}, \binits{E.W.}},
\bauthor{\bsnm{Groth}, \binits{M.}},
\bauthor{\bsnm{Scotti}, \binits{F.}},
\bauthor{\bsnm{Sontag}, \binits{A.C.}},
\bauthor{\bsnm{Truong}, \binits{D.D.}},
\bauthor{\bsnm{Wilcox}, \binits{R.S.}}:
\batitle{Calibration improvements expand filterscope diagnostic use}.
\bjtitle{Review of Scientific Instruments}
\bvolume{95}(\bissue{2}),
\bfpage{023504}
(\byear{2024})
\doiurl{10.1063/5.0175421}
\end{barticle}
\endbibitem

\bibitem[\protect\citeauthoryear{Truong and Austin}{2014}]{truong2014high}
\begin{barticle}
\bauthor{\bsnm{Truong}, \binits{D.D.}},
\bauthor{\bsnm{Austin}, \binits{M.E.}}:
\batitle{High spatial resolution upgrade of the electron cyclotron emission radiometer for the {DIII-D} tokamak}.
\bjtitle{Review of Scientific Instruments}
\bvolume{85}(\bissue{11}),
\bfpage{11}--\blpage{814}
(\byear{2014})
\doiurl{10.1063/1.4889737}
\end{barticle}
\endbibitem

\bibitem[\protect\citeauthoryear{Joung et~al.}{2026a}]{joung2026explainable}
\begin{barticle}
\bauthor{\bsnm{Joung}, \binits{S.}},
\bauthor{\bsnm{Kim}, \binits{J.}},
\bauthor{\bsnm{Smith}, \binits{D.R.}},
\bauthor{\bsnm{Gill}, \binits{K.}},
\bauthor{\bsnm{McKee}, \binits{G.}},
\bauthor{\bsnm{Yan}, \binits{Z.}},
\bauthor{\bsnm{Geiger}, \binits{B.}},
\bauthor{\bsnm{Coffee}, \binits{R.}},
\bauthor{\bsnm{Jalalvand}, \binits{A.}},
\bauthor{\bsnm{Kolemen}, \binits{E.}}:
\batitle{Explainable tokamak-agnostic forecasting of fusion plasma instability via megahertz turbulent fluctuations}.
\bjtitle{Communications Physics}
\bvolume{9}(\bissue{1}),
\bfpage{301}
(\byear{2026})
\doiurl{10.1038/s42005-026-02689-2}
\end{barticle}
\endbibitem

\bibitem[\protect\citeauthoryear{Joung et~al.}{2026b}]{joungSubmittedRadialResolutionEnhancement}
\begin{botherref}
\oauthor{\bsnm{Joung}, \binits{S.}}, et al.:
Neural stitching framework for locally observed broadband turbulence in DIII-D.
Submitted to Nuclear Fusion
(2026)
\end{botherref}
\endbibitem

\bibitem[\protect\citeauthoryear{Samaddar et~al.}{2025}]{samaddar2025spatiotemporal}
\begin{barticle}
\bauthor{\bsnm{Samaddar}, \binits{A.}},
\bauthor{\bsnm{Gong}, \binits{Q.}},
\bauthor{\bsnm{Madireddy}, \binits{S.}},
\bauthor{\bsnm{Hansen}, \binits{C.}},
\bauthor{\bsnm{Joung}, \binits{S.}},
\bauthor{\bsnm{Smith}, \binits{D.R.}},
\bauthor{\bsnm{Sun}, \binits{Y.}},
\bauthor{\bsnm{Ebrahimi}, \binits{F.}},
\bauthor{\bsnm{Balaprakash}, \binits{P.}},
\bauthor{\bsnm{Nelson}, \binits{A.O.}}:
\batitle{Spatiotemporal forecasting of the edge localized modes in tokamak plasmas using neural networks}.
\bjtitle{Machine Learning: Science and Technology}
\bvolume{6},
\bfpage{035041}
(\byear{2025})
\doiurl{10.1088/2632-2153/adfb41}
\end{barticle}
\endbibitem

\bibitem[\protect\citeauthoryear{McKee et~al.}{2010}]{mckee2010widefield}
\begin{barticle}
\bauthor{\bsnm{McKee}, \binits{G.R.}},
\bauthor{\bsnm{Fonck}, \binits{R.J.}},
\bauthor{\bsnm{Shafer}, \binits{M.W.}},
\bauthor{\bsnm{Uzun-Kaymak}, \binits{I.U.}},
\bauthor{\bsnm{Yan}, \binits{Z.}}:
\batitle{Wide-field turbulence imaging with beam emission spectroscopy}.
\bjtitle{Review of Scientific Instruments}
\bvolume{81}(\bissue{10}),
\bfpage{10}--\blpage{741}
(\byear{2010})
\doiurl{10.1063/1.3495788}
\end{barticle}
\endbibitem

\bibitem[\protect\citeauthoryear{Lipman et~al.}{2023}]{lipman2023flow}
\begin{bchapter}
\bauthor{\bsnm{Lipman}, \binits{Y.}},
\bauthor{\bsnm{Chen}, \binits{R.T.Q.}},
\bauthor{\bsnm{Ben-Hamu}, \binits{H.}},
\bauthor{\bsnm{Nickel}, \binits{M.}},
\bauthor{\bsnm{Le}, \binits{M.}}:
\bctitle{Flow matching for generative modeling}.
In: \bbtitle{The Eleventh International Conference on Learning Representations}
(\byear{2023}).
\burl{https://openreview.net/forum?id=PqvMRDCJT9t}
\end{bchapter}
\endbibitem

\bibitem[\protect\citeauthoryear{Tong et~al.}{2024}]{tong2024improving}
\begin{botherref}
\oauthor{\bsnm{Tong}, \binits{A.}},
\oauthor{\bsnm{FATRAS}, \binits{K.}},
\oauthor{\bsnm{Malkin}, \binits{N.}},
\oauthor{\bsnm{Huguet}, \binits{G.}},
\oauthor{\bsnm{Zhang}, \binits{Y.}},
\oauthor{\bsnm{Rector-Brooks}, \binits{J.}},
\oauthor{\bsnm{Wolf}, \binits{G.}},
\oauthor{\bsnm{Bengio}, \binits{Y.}}:
Improving and generalizing flow-based generative models with minibatch optimal transport.
Transactions on Machine Learning Research
(2024).
Expert Certification
\end{botherref}
\endbibitem

\bibitem[\protect\citeauthoryear{Papamakarios et~al.}{2021}]{papamakarios2021normalizing}
\begin{barticle}
\bauthor{\bsnm{Papamakarios}, \binits{G.}},
\bauthor{\bsnm{Nalisnick}, \binits{E.}},
\bauthor{\bsnm{Rezende}, \binits{D.J.}},
\bauthor{\bsnm{Mohamed}, \binits{S.}},
\bauthor{\bsnm{Lakshminarayanan}, \binits{B.}}:
\batitle{Normalizing flows for probabilistic modeling and inference}.
\bjtitle{Journal of Machine Learning Research}
\bvolume{22}(\bissue{57}),
\bfpage{1}--\blpage{64}
(\byear{2021})
\end{barticle}
\endbibitem

\bibitem[\protect\citeauthoryear{Albergo et~al.}{2023}]{albergo2023stochastic}
\begin{botherref}
\oauthor{\bsnm{Albergo}, \binits{M.S.}},
\oauthor{\bsnm{Boffi}, \binits{N.M.}},
\oauthor{\bsnm{Vanden-Eijnden}, \binits{E.}}:
Stochastic interpolants: A unifying framework for flows and diffusions.
arXiv preprint arXiv:2303.08797
(2023)
\end{botherref}
\endbibitem

\bibitem[\protect\citeauthoryear{Song et~al.}{2020}]{song2020score}
\begin{botherref}
\oauthor{\bsnm{Song}, \binits{Y.}},
\oauthor{\bsnm{Sohl-Dickstein}, \binits{J.}},
\oauthor{\bsnm{Kingma}, \binits{D.P.}},
\oauthor{\bsnm{Kumar}, \binits{A.}},
\oauthor{\bsnm{Ermon}, \binits{S.}},
\oauthor{\bsnm{Poole}, \binits{B.}}:
Score-based generative modeling through stochastic differential equations.
arXiv preprint arXiv:2011.13456
(2020)
\end{botherref}
\endbibitem

\bibitem[\protect\citeauthoryear{Liu et~al.}{2022}]{liu2022flow}
\begin{botherref}
\oauthor{\bsnm{Liu}, \binits{X.}},
\oauthor{\bsnm{Gong}, \binits{C.}},
\oauthor{\bsnm{Liu}, \binits{Q.}}:
Flow straight and fast: Learning to generate and transfer data with rectified flow.
arXiv preprint arXiv:2209.03003
(2022)
\end{botherref}
\endbibitem

\bibitem[\protect\citeauthoryear{Tong et~al.}{2020}]{tong2020trajectorynet}
\begin{bchapter}
\bauthor{\bsnm{Tong}, \binits{A.}},
\bauthor{\bsnm{Huang}, \binits{J.}},
\bauthor{\bsnm{Wolf}, \binits{G.}},
\bauthor{\bsnm{Van~Dijk}, \binits{D.}},
\bauthor{\bsnm{Krishnaswamy}, \binits{S.}}:
\bctitle{Trajectorynet: A dynamic optimal transport network for modeling cellular dynamics}.
In: \bbtitle{International Conference on Machine Learning},
pp. \bfpage{9526}--\blpage{9536}
(\byear{2020}).
\bcomment{PMLR}
\end{bchapter}
\endbibitem

\bibitem[\protect\citeauthoryear{Peebles and Xie}{2023}]{Peebles_2023_ICCV}
\begin{bchapter}
\bauthor{\bsnm{Peebles}, \binits{W.}},
\bauthor{\bsnm{Xie}, \binits{S.}}:
\bctitle{Scalable diffusion models with transformers}.
In: \bbtitle{Proceedings of the IEEE/CVF International Conference on Computer Vision (ICCV)},
pp. \bfpage{4195}--\blpage{4205}
(\byear{2023})
\end{bchapter}
\endbibitem

\bibitem[\protect\citeauthoryear{Woo et~al.}{2024}]{pmlr-v235-woo24a}
\begin{bchapter}
\bauthor{\bsnm{Woo}, \binits{G.}},
\bauthor{\bsnm{Liu}, \binits{C.}},
\bauthor{\bsnm{Kumar}, \binits{A.}},
\bauthor{\bsnm{Xiong}, \binits{C.}},
\bauthor{\bsnm{Savarese}, \binits{S.}},
\bauthor{\bsnm{Sahoo}, \binits{D.}}:
\bctitle{Unified training of universal time series forecasting transformers}.
In: \beditor{\bsnm{Salakhutdinov}, \binits{R.}},
\beditor{\bsnm{Kolter}, \binits{Z.}},
\beditor{\bsnm{Heller}, \binits{K.}},
\beditor{\bsnm{Weller}, \binits{A.}},
\beditor{\bsnm{Oliver}, \binits{N.}},
\beditor{\bsnm{Scarlett}, \binits{J.}},
\beditor{\bsnm{Berkenkamp}, \binits{F.}} (eds.)
\bbtitle{Proceedings of the 41st International Conference on Machine Learning}.
\bsertitle{Proceedings of Machine Learning Research},
vol. \bseriesno{235},
pp. \bfpage{53140}--\blpage{53164}.
\bpublisher{PMLR}, \blocation{???}
(\byear{2024}).
\burl{https://proceedings.mlr.press/v235/woo24a.html}
\end{bchapter}
\endbibitem

\bibitem[\protect\citeauthoryear{Liu et~al.}{2025}]{ICLR2025_d09820e2}
\begin{bchapter}
\bauthor{\bsnm{Liu}, \binits{Y.}},
\bauthor{\bsnm{Qin}, \binits{G.}},
\bauthor{\bsnm{Huang}, \binits{X.}},
\bauthor{\bsnm{Wang}, \binits{J.}},
\bauthor{\bsnm{Long}, \binits{M.}}:
\bctitle{Timer-xl: Long-context transformers for unified time series forecasting}.
In: \beditor{\bsnm{Yue}, \binits{Y.}},
\beditor{\bsnm{Garg}, \binits{A.}},
\beditor{\bsnm{Peng}, \binits{N.}},
\beditor{\bsnm{Sha}, \binits{F.}},
\beditor{\bsnm{Yu}, \binits{R.}} (eds.)
\bbtitle{International Conference on Learning Representations},
vol. \bseriesno{2025},
pp. \bfpage{83982}--\blpage{84006}
(\byear{2025}).
\burl{https://proceedings.iclr.cc/paper_files/paper/2025/file/d09820e292f915d77fa717d228c425ee-Paper-Conference.pdf}
\end{bchapter}
\endbibitem

\bibitem[\protect\citeauthoryear{Lugmayr et~al.}{2022}]{lugmayr2022repaint}
\begin{bchapter}
\bauthor{\bsnm{Lugmayr}, \binits{A.}},
\bauthor{\bsnm{Danelljan}, \binits{M.}},
\bauthor{\bsnm{Romero}, \binits{A.}},
\bauthor{\bsnm{Yu}, \binits{F.}},
\bauthor{\bsnm{Timofte}, \binits{R.}},
\bauthor{\bsnm{Van~Gool}, \binits{L.}}:
\bctitle{Repaint: Inpainting using denoising diffusion probabilistic models}.
In: \bbtitle{Proceedings of the IEEE/CVF Conference on Computer Vision and Pattern Recognition},
pp. \bfpage{11461}--\blpage{11471}
(\byear{2022})
\end{bchapter}
\endbibitem

\bibitem[\protect\citeauthoryear{Fenstermacher et~al.}{2025}]{fenstermacher2025progress}
\begin{barticle}
\bauthor{\bsnm{Fenstermacher}, \binits{M.}},
\bauthor{\bsnm{Baylor}, \binits{L.}},
\bauthor{\bsnm{Luna}, \binits{E.}},
\bauthor{\bsnm{Dunne}, \binits{M.}},
\bauthor{\bsnm{Huijsmans}, \binits{G.}},
\bauthor{\bsnm{Kirk}, \binits{A.}},
\bauthor{\bsnm{Laggner}, \binits{F.}},
\bauthor{\bsnm{Osborne}, \binits{T.}},
\bauthor{\bsnm{Paz-Soldan}, \binits{C.}},
\bauthor{\bsnm{Saarelma}, \binits{S.}}, \betal:
\batitle{Progress in pedestal and edge physics: Chapter 3 of the special issue: on the path to tokamak burning plasma operation}.
\bjtitle{Nuclear Fusion}
\bvolume{65}(\bissue{5}),
\bfpage{053001}
(\byear{2025})
\end{barticle}
\endbibitem

\bibitem[\protect\citeauthoryear{Cao et~al.}{2024}]{cao2024latent}
\begin{barticle}
\bauthor{\bsnm{Cao}, \binits{Q.}},
\bauthor{\bsnm{Goswami}, \binits{S.}}, \betal:
\batitle{Learning nonlinear operators in latent spaces for real-time predictions of complex dynamics in physical systems}.
\bjtitle{Nature Communications}
\bvolume{15},
\bfpage{5101}
(\byear{2024})
\doiurl{10.1038/s41467-024-49411-w}
\end{barticle}
\endbibitem

\bibitem[\protect\citeauthoryear{Hofler et~al.}{2025}]{hofler2025gene}
\begin{barticle}
\bauthor{\bsnm{Hofler}, \binits{K.}},
\bauthor{\bsnm{Gorler}, \binits{T.}},
\bauthor{\bsnm{Happel}, \binits{T.}}, \betal:
\batitle{Milestone in predicting core plasma turbulence: successful multi-channel validation of the gyrokinetic code gene}.
\bjtitle{Nature Communications}
\bvolume{16},
\bfpage{2558}
(\byear{2025})
\doiurl{10.1038/s41467-025-56997-2}
\end{barticle}
\endbibitem

\end{thebibliography}


\begin{appendices}
\renewcommand{\theHsection}{ED.\Alph{section}}
\renewcommand{\theHequation}{ED.\Alph{section}.\arabic{equation}}
\renewcommand{\theHfigure}{ED.\Alph{section}.\arabic{figure}}
\renewcommand{\theHtable}{ED.\Alph{section}.\arabic{table}}
\section{Extended Data: Model Hyperparameters}

Table~\ref{tab:hyperparams} summarizes the architectural configurations and training hyperparameters of HELIOS and the masked autoencoder (MAE) baseline used in this study. Both models were trained on the same 2,920 ELM events, comprising 276 synchronized diagnostic channels with a sequence length of 5,120 time steps, using 100,000 optimization steps and a batch size of four. Both employed the AdamW optimizer with zero weight decay, while their learning rates were set to ($1\times10^{-4}$) for HELIOS and ($3\times10^{-5}$) for MAE. HELIOS employs a flow-matching transformer consisting of 24 transformer blocks, a hidden dimension of 1,024 and 16 attention heads, with each diagnostic trajectory divided into ten temporal patches of 512 time steps. In contrast, MAE represents each diagnostic channel as a single token and uses seven encoder blocks and four decoder blocks, a hidden dimension of 1,552, eight attention heads and a 256-dimensional latent bottleneck. MAE additionally employs a random channel-masking ratio of 25\% and a dropout rate of 0.2, whereas HELIOS learns a joint generative distribution without a fixed training-mask ratio. The resulting models have comparable numbers of trainable parameters, approximately 458.1 million for HELIOS and 450.1 million for MAE, enabling comparisons of their reconstruction capabilities at similar model scales despite their distinct learning objectives and architectural designs.

\begin{table}[b]
\begin{tabular}{|c|c|c|}
\hline
\textbf{Hyperparameters} & \textbf{HELIOS} & \textbf{MAE} \\
\hline
%
Training ELM events & 2,920 & 2,920 \\
\# steps & 100K & 100K \\
Training batch size & 4 & 4 \\
Optimizer & AdamW & AdamW \\
Learning rate & 1e-4 & 3e-5 \\
Weight decay & 0 & 0 \\
Hidden dimension & 1024 & 1552 \\
Depth & 24 transformer blocks & 7 encoder / 4 decoder blocks \\
Number of attention heads & 16 & 8 \\
Patch size (time steps) & 512 & -- \\
Number of patches & 10 & -- \\
Sequence length & 5120 & 5120 \\
Input variables (channels) & 276 & 276 \\
Latent/bottleneck dimension & -- & 256 \\
Mask ratio & -- & 0.25 \\
Dropout & -- & 0.2 \\
Total trainable parameters & 458.1M & 450.1M \\
\hline
\end{tabular}
\vspace{0.2cm}
\caption{Hyperparameter settings for the HELIOS and MAE models.}
\label{tab:hyperparams}
\end{table}

\section{Extended Data: Diagnostic-family and scalar completion}

\begin{figure}[H]
\centering
\begin{subfigure}{0.47\textwidth}
\centering
\includegraphics[width=\linewidth]{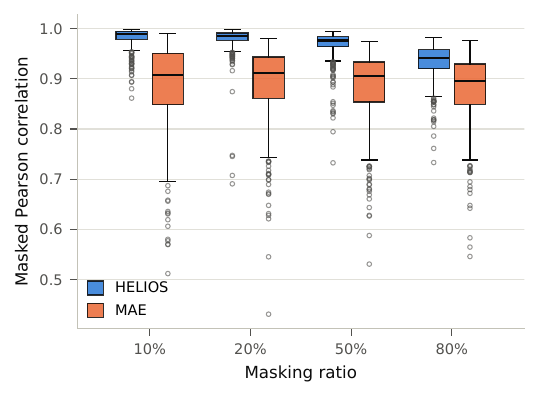}
\caption{Reconstruction correlation as the randomly masked fraction increases.}
\end{subfigure}\hfill
\begin{subfigure}{0.47\textwidth}
\centering
\includegraphics[width=\linewidth]{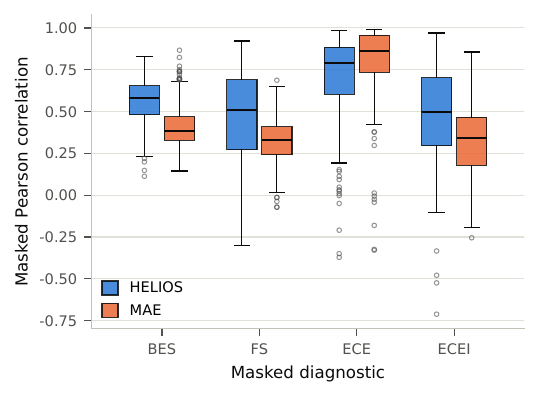}
\caption{Reconstruction correlation when an entire diagnostic group is removed.}
\end{subfigure}
    \caption{\textbf{Multi-diagnostic redundancy supports flexible masking, with diagnostic-dependent recoverability.} \textbf{a}, Distribution of masked-entry correlation under random masking of 10, 20, 50 and 80\% of channels for HELIOS (blue) and the MAE baseline (orange). The median HELIOS correlation is at least 0.96 at 50\% missingness and approximately 0.94 at 80\% missingness. \textbf{b}, Correlation when all channels belonging to BES, FS, ECE or ECEI are withheld simultaneously and generated using the remaining diagnostic families. Entire-family removal exposes a stronger dependence on the available experimental context, particularly for localized fluctuation measurements.%
    }
\label{fig:masking}
\end{figure}

\begin{figure}[htbp]
        \centering
        \hspace*{-1.35cm}
        \includegraphics[width=.99\linewidth]{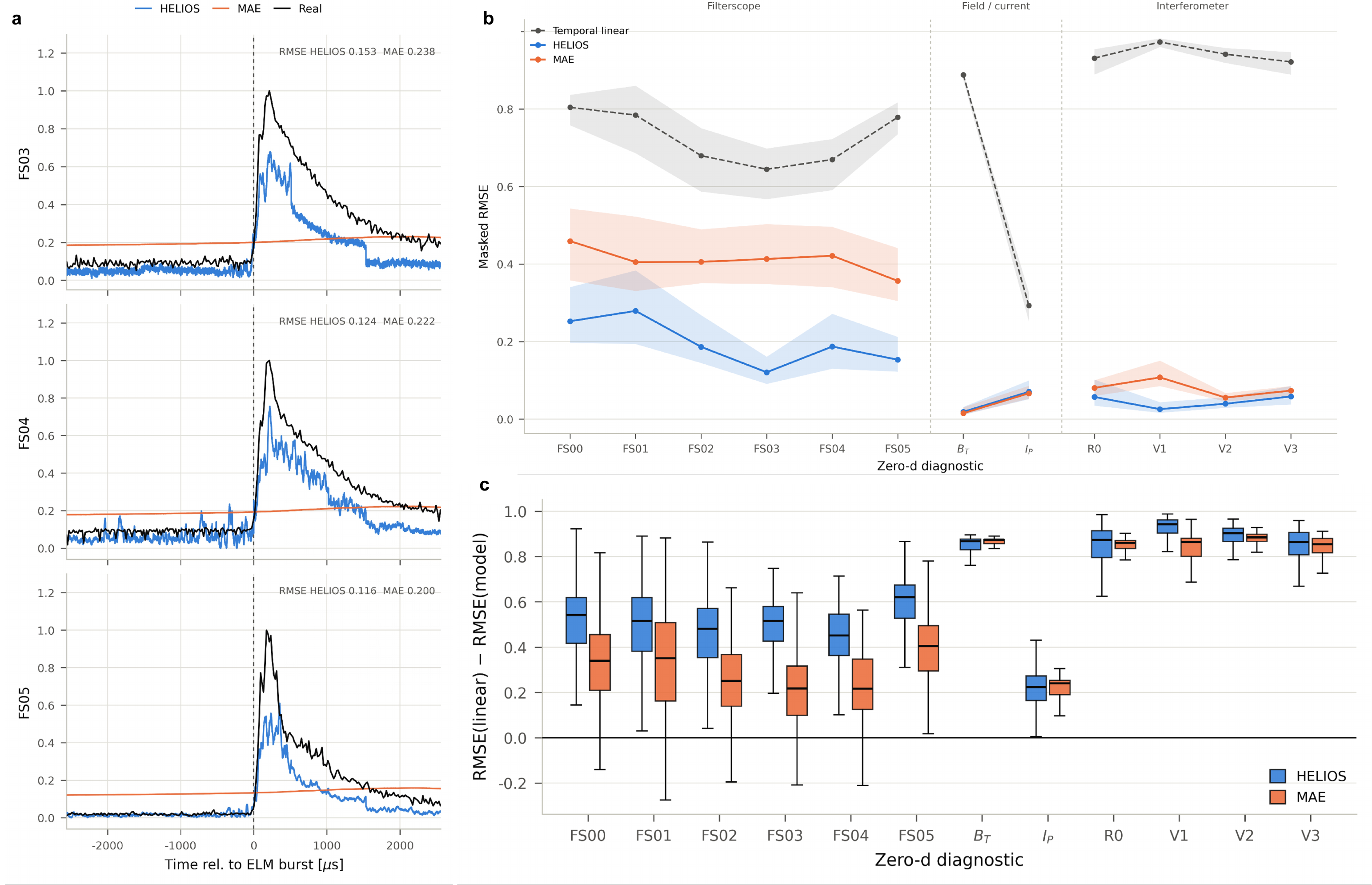}
        \caption{\textbf{Conditional generation of scalar and low-dimensional tokamak signals.} \textbf{a}, Representative filterscope $D_\alpha$ trajectories with the entire FS family withheld: original measurements and reconstructions from HELIOS and MAE. \textbf{b}, Channelwise reconstruction RMSE for the six FS signals and interferometry and magnetic-context variables, compared with available baseline methods. \textbf{c}, Distribution of the improvement in masked-signal reconstruction error over the baseline, $\Delta\mathrm{RMSE}=\mathrm{RMSE}_{\mathrm{baseline}}-\mathrm{RMSE}_{\mathrm{HELIOS}}$, across the scalar diagnostic variables. These results complement the spatially resolved BES and ECE tests.
        }
        \hspace*{-23.35cm}
        \label{fig:scalarED}
\end{figure}

The heterogeneous dataset also contains scalar or low-dimensional measurements not arranged as spatial arrays. For the $(B_t,I_p)$ pair, four interferometer signals $(r0,v1,v2,v3)$ and six filterscope $D_\alpha$ signals, we compare HELIOS completion with the zero-filled missing-input reference in normalized space. The median normalized RMSE falls from 0.492 to 0.046 for $(B_t,I_p)$, from 0.944 to 0.045 for interferometry and from 0.719 to 0.317 for FS. The fractions of event-variable cases improved are 0.984, 0.987 and 0.923, respectively. Filterscope reconstructions recover the approximate burst timing and ELM-correlated structure even when the peak amplitudes are underestimated. Across diagnostic families, the Pearson correlation distributions in Extended Data Fig.~\ref{fig:masking} distinguish random partial masking from complete diagnostic removal, and indicate the progressive reduction in available redundant information. In Extended Data Fig.~\ref{fig:scalarED}a, the three representative FS trajectories follow the ELM-associated burst timing even when the reconstructed peak height differs from the measured trace. The channel-resolved RMSE comparisons and error-difference distributions in Fig.~\ref{fig:scalarED}b,c provide the statistical context for this observation. These results accompany the more spatially detailed analyses in the main text.





\begin{figure}[htbp]
        \centering
        \hspace*{-1.35cm}
        \includegraphics[width=.99\linewidth]{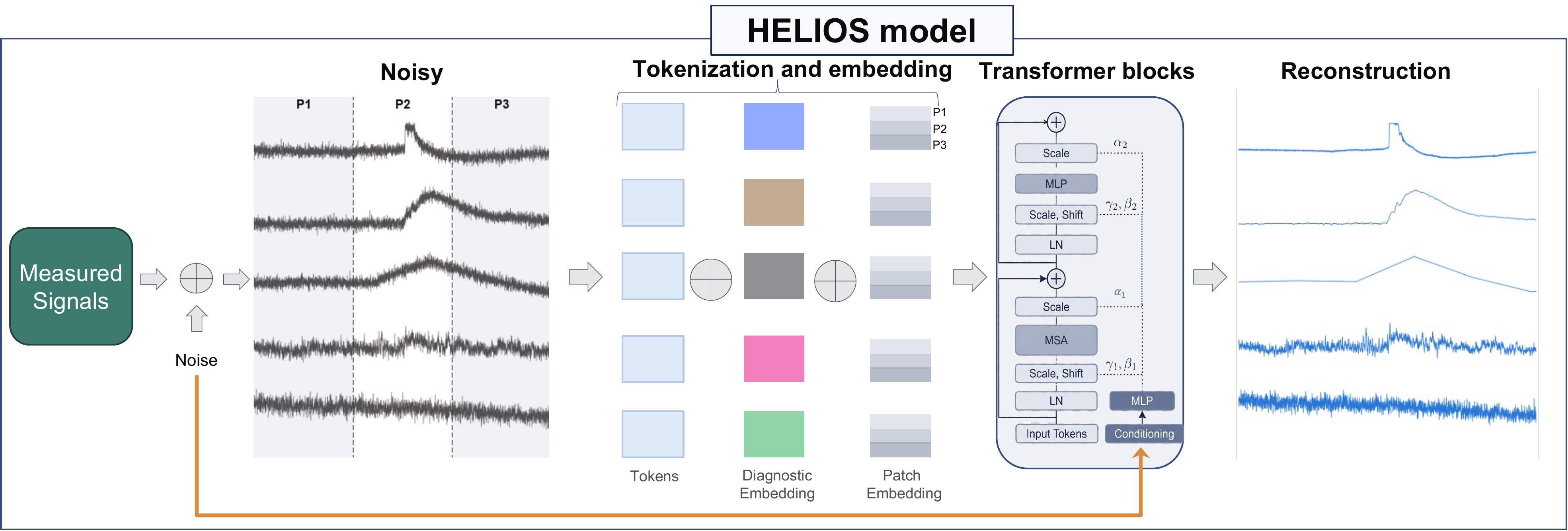}
        \caption{HELIOS is a flow-matching framework used to learn a single joint distribution over all diagnostic trajectories, enabling any-to-any diagnostic inference. HELIOS learns the joint distribution over all diagnostics using a denoising transformer architecture that reconstructs diagnostics from different levels of noise-injected trajectories.
        }
        \hspace*{-23.35cm}
        \label{fig:architecture}
\end{figure}

\end{appendices}

\end{document}